\pdfoutput=1
\documentclass[11pt]{article}

\usepackage[preprint]{acl}

\usepackage{times}
\usepackage{latexsym}
\usepackage[T1]{fontenc}
\usepackage[utf8]{inputenc}
\usepackage{microtype}
\usepackage{inconsolata}
\usepackage{graphicx}
\usepackage{booktabs}
\usepackage{multirow}
\usepackage{amsmath}
\usepackage{amssymb}
\usepackage{xcolor}
\usepackage{fontawesome5}
\newcommand{\linkicon}[1]{\raisebox{-0.2em}{\includegraphics[height=1.1em]{figures/icons/#1.pdf}}}
\newcommand{\urlhome}{https://jinzijie-bupt.github.io/Deixis/}
\newcommand{\urlcode}{https://github.com/jinzijie-bupt/Deixis}
\newcommand{\urlmodel}{https://huggingface.co/collections/jinzijie-bupt/deixis-6b335a2e0444e0ac9a098ce0}
\newcommand{\urldata}{https://huggingface.co/datasets/jinzijie-bupt/Deixis}

\newcommand{\method}{Deixis}
\newcommand{\pizf}{$\pi_{0.5}$}

\title{Deixis: Following Counterfactual Robot Instructions through Two Points}

\author{%
  Zijie Jin\textsuperscript{1}\quad
  Shuai Zhao\textsuperscript{1}\thanks{Corresponding author.}\quad
  Chaomin Huang\textsuperscript{2}\quad
  Haoran Tao\textsuperscript{3}\\
  \bfseries Tianchi Xu\textsuperscript{4}\quad
  Changyue Shi\textsuperscript{2}\quad
  Yufeng Zhang\textsuperscript{5}\quad
  Jianguo Qiu\textsuperscript{2}\\[4pt]
  \normalfont\normalsize\textsuperscript{1}Beijing University of Posts and Telecommunications\quad
  \textsuperscript{2}Peking University\\
  \normalfont\normalsize\textsuperscript{3}Institute of Automation, Chinese Academy of Sciences\quad
  \textsuperscript{4}Tsinghua University\quad
  \textsuperscript{5}Tencent\\[3pt]
  \normalfont\normalsize\texttt{\{\href{mailto:jinzijie@bupt.edu.cn}{\textcolor{black}{jinzijie}},\href{mailto:zhaoshuaiby@bupt.edu.cn}{\textcolor{black}{zhaoshuaiby}}\}@bupt.edu.cn}\\[5pt]
  \normalfont\normalsize\href{\urlhome}{\textcolor{black}{\linkicon{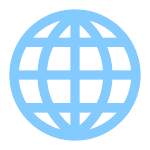}\ Homepage}}\hspace{2em}%
  \href{\urlcode}{\textcolor{black}{\faGithub\ Code}}\hspace{2em}%
  \href{\urlmodel}{\textcolor{black}{\linkicon{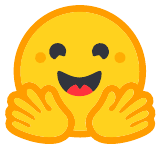}\ Model}}\hspace{2em}%
  \href{\urldata}{\textcolor{black}{\linkicon{hf}\ Data}}%
}

\begin{document}
\maketitle

\begin{abstract}
Vision-language-action models fine-tuned on robot demonstrations often ignore the instruction. Asked to pick up a ramekin where they were trained to move a bowl, they move the bowl. \method{}, named after words like ``this'' that refer by pointing, passes the instruction to the policy only as two points. A fine-tuned vision-language model, the pointer, reads instruction and image and marks the object to pick and the place to put it. The policy sees the image centred on or masked around these points, under a fixed prompt. On LIBERO-CF Spatial, which changes only the instruction, success rises from 7\% to 53\% for X-VLA and from 20\% to 61\% for \pizf{} over the same policy fine-tuned with the instruction. On VLABench, the first object grasped is more often the instructed one, but only \pizf{} completes more tasks, and X-VLA loses success on the original instructions. With policy weights fixed, retraining the pointer on negation raises success on negated instructions, with two candidate bowls, from about one to about eight in ten, and retraining it on translated instructions raises success in Chinese and German. Also reading the words changes little on LIBERO-CF Spatial, helps X-VLA with grocery items and hurts \pizf{} under negation.
\end{abstract}

\section{Introduction}
\label{sec:intro}

\begin{figure}[t]
  \centering
  \includegraphics[width=\columnwidth]{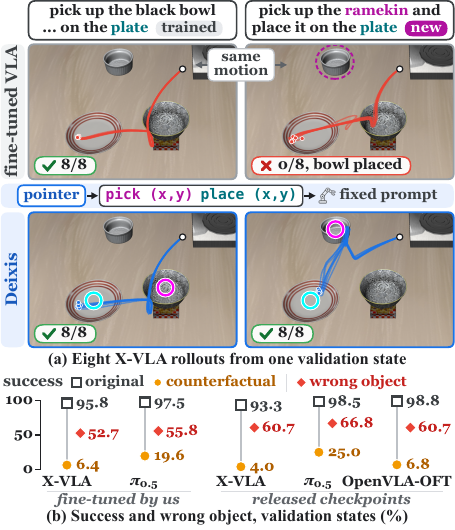}
  \caption{Fine-tuned VLAs, ours and released, repeat the trained motion when the instruction changes, and with \method{} the motion follows the instruction. (a)~X-VLA gripper paths in eight rollouts from one CF-Spatial validation state. Asked for the ramekin, the baseline puts the bowl on the plate in seven. Rings: the pointer's first pick and place points. (b)~The same failure in five policies without \method{} (\%, validation). Diamonds: wrong placements with counterfactual instructions. Our two pool three seeds.}
  \label{fig:teaser}
\end{figure}

Vision-language-action (VLA) models build on pretrained vision-language backbones, so a VLA fine-tuned on robot demonstrations should learn new motions and still understand instructions. Yet fine-tuned policies often ignore what they are told. A policy trained in a kitchen scene to move the black bowl to the plate usually moves the bowl again when it is asked for the ramekin in the same scene (Figure~\ref{fig:teaser}). Recent robustness studies report the same \citep{liberopro2025,liberoplus2025}. In our experiments, X-VLA \citep{xvla2025} fine-tuned on the LIBERO benchmark \citep{liu2023libero} puts a different object on the plate than the one it was asked for in more than half of such episodes.

The demonstrations do not force the policy to read the instruction. In LIBERO-Spatial each layout has a single instruction, so a policy can reach full success on the standard benchmark by recognising the layout and replaying the matching motion. Counterfactual instructions remove this shortcut. They keep the scene and ask for a different object or destination that is present and reachable, much like contrast sets in NLP \citep{gardner2020contrast,kaushik2020cad}. LIBERO-CF provides such instructions for LIBERO scenes \citep{liberocf2026}. Existing fixes keep the instruction inside the VLA and try to make it count for more \citep{liberocf2026,yang2026craft,zhang2026icbench}. There it may still compete with the learned motion.

We let the instruction reach the policy only as points in the image. A new instruction then changes what the policy sees. \method{}, named after words such as ``this'' and ``there'' that refer by pointing, splits instruction following into two steps. A vision-language model, the pointer, reads the instruction and the front camera image and outputs two points, the object to pick and the place to put it. This is referring-expression comprehension \citep{kazemzadeh2014referitgame,mao2016generation}, plus a second expression for the destination. The policy then acts on the camera image centred on or masked around these points, under a fixed prompt (Figure~\ref{fig:teaser}).

We compare each policy with the same model fine-tuned on the same LIBERO demonstrations with the instruction as its prompt. On counterfactual LIBERO-Spatial instructions in new initial states, \method{} raises the success rate of both policies by more than forty points (Table~\ref{tab:main}). On VLABench the first object that either policy grasps is the instructed one more often (Section~\ref{sec:cf-results}).

A policy that never reads the words can also be taught new language from labelled images, with no new demonstrations and no change to its weights. Take negation. A pointer that has not learned negation usually marks the excluded bowl, and both policies follow about one in ten instructions such as ``pick the bowl not between the plate and the ramekin''. Once the pointer is retrained on negated expressions, the same policy weights follow about eight in ten, averaged over three pointer seeds. A pointer retrained on machine-translated instructions raises the validation success of both policies on Chinese and German instructions (Section~\ref{sec:pointer-edits}).

Two points leave out what kind of object the policy is about to grasp. We therefore train each policy with the instruction in half of its samples, and test the same weights with and without the words. On LIBERO-CF Spatial the words change little, so the gain there comes from the points and the inputs built around them. They help X-VLA with named grocery items and leave its success under negation unchanged. For \pizf{}, reading a negated instruction costs more than a quarter of its success (Section~\ref{sec:keep}).

Points and boxes have been used to guide robots before \citep{robopoint2024,moka2024,hamster2025,zhang2025peek,yu2025pointvla}, and some of these systems also keep the instruction away from the action model. We contribute
\begin{itemize}
  \item evidence that a policy with fixed weights follows new language, negated or translated, when only its pointer is retrained;
  \item a comparison, on the same weights, of what reading the words adds to a policy that already has the points;
  \item a two-point interface, with input changes designed for each of two VLAs, X-VLA and \pizf{} \citep{pi2025pi05}, that raises success on counterfactual instructions over fine-tuning with the instruction.
\end{itemize}

\section{Counterfactual Instructions}
\label{sec:diagnosis}

\paragraph{Fine-tuned VLAs place the wrong object.}
We ran the released LIBERO checkpoints of X-VLA, \pizf{} and OpenVLA-OFT \citep{kim2025oft} and our own fine-tuned versions on validation states (Figure~\ref{fig:teaser}b). Each succeeds in almost every episode with the original instruction and in few with a counterfactual one, and in more than half of the counterfactual episodes it places the wrong object.

\paragraph{Evaluation sets.}
CF-Spatial is the spatial suite of LIBERO-CF \citep{liberocf2026}, fifteen alternative instructions on LIBERO-Spatial layouts. Five of them, the bowl tasks, pick one of two identical black bowls by a spatial relation (``the black bowl next to the plate''). The other ten ask for the cookie box or the ramekin, which no LIBERO training task picks up, so they also need a grasp that no fine-tuning demonstration shows. CF-Object, the object suite of LIBERO-CF, asks for a different grocery item than the one trained in that layout. From LIBERO-PRO \citep{liberopro2025} we take two perturbations of the spatial suite, moving the plate and changing the goal together with its instruction. For negation we write nine tasks of the form ``pick the black bowl not next to the plate'', whose answer is the other bowl, and draw three sets of new states for them. We changed the pointer's training data after seeing results on the first two sets, so tables report the third unless noted. A further, paired set asks for both bowls of a state, one by a relation and the other by its negation. On VLABench \citep{vlabench2025}, our counterfactual instructions for five pick-and-place tasks name a rarely requested object, pick one of two identical objects by its side of a container, or exclude one by negation. Appendix~\ref{app:sets} gives sizes (Table~\ref{tab:sets}) and construction.

\paragraph{Validation and test.}
An initial state fixes where the objects start. Design choices were made on validation states, mainly 40 of the 50 official initial states of each task. Every benchmark but LIBERO-PRO is tested on new initial states (Table~\ref{tab:sets}). A $\dagger$ in the tables marks test sets on which we also ran earlier versions of the method (Appendix~\ref{app:testuse}).

\paragraph{Metrics.}
An episode succeeds when the instructed goal holds at the end. We also count episodes that end with a wrong object on the destination, which LIBERO-CF calls biased \citep{liberocf2026} and our tables call wrong. On VLABench, where every policy completes few counterfactual tasks, we record whether the first stable grasp, the first object held for three consecutive policy steps, is on the instructed object, on another object, or never happens.

\section{Instructions as Two Points}
\label{sec:method}

\begin{figure*}[t]
  \centering
  \includegraphics[width=\textwidth]{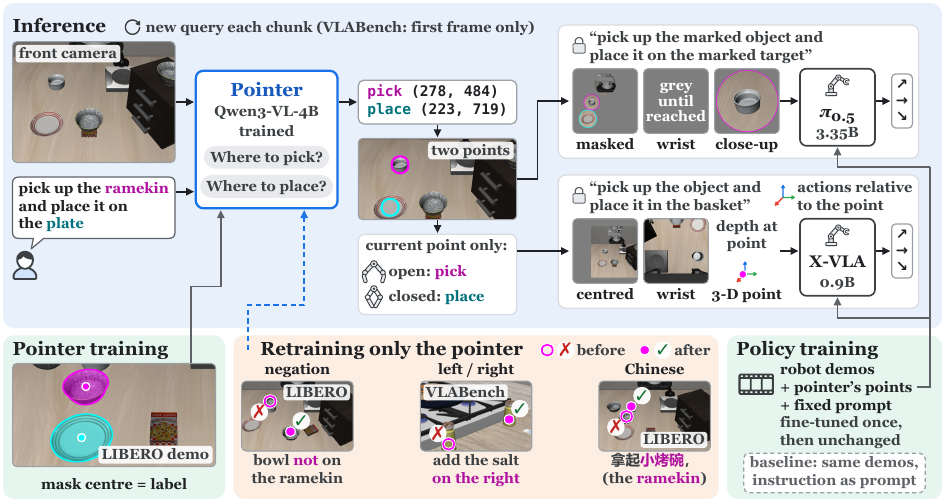}
  \caption{\method{} routes the instruction through one pointer, so policies fine-tuned once under a fixed prompt follow new language when only the pointer is retrained. Top: the views each policy receives, with both points for \pizf{} and the current point for X-VLA. Bottom middle: first validation frames where the pointer misses before retraining and hits after it. The dashed arrow marks the retrained pointer replacing the original one.}
  \label{fig:method}
\end{figure*}

\method{} has two parts (Figure~\ref{fig:method}). A pointer reads the instruction and the front camera image and returns a pick point and a place point. The policy receives the camera images, the two points and a prompt that does not change with the instruction. In every LIBERO episode X-VLA is told to ``pick up the object and place it in the basket'', even when the instruction names the plate, and \pizf{} to ``pick up the marked object and place it on the marked target''. Within a task, a new instruction can therefore affect the action only through the points.

\subsection{Pointer}
The pointer is Qwen3-VL-4B \citep{qwen3vl2025}, fully fine-tuned to answer two questions about an instruction and an image: where is the object to pick, and where must it be placed. It answers with text coordinates, as pointing VLMs such as RoboPoint do \citep{robopoint2024}, on a 0--1000 grid. Training labels come from the simulator, on LIBERO the centre of the object's mask for picking and of the destination's mask for placing. The training images are LIBERO training scenes and re-arranged LIBERO layouts in which the bowl a relation refers to is on either side about equally often, so that position alone does not give the answer. No test initial state, and no CF-Spatial combination of scene, object and instruction, is used to train the pointer or the policies (Appendix~\ref{app:sets}). We call this model the base pointer.

To extend the language, we retrain the pointer with the same recipe and more data (Table~\ref{tab:pointers}). The negation pointer adds expressions with ``not'' over generated scenes, mixed with positive versions of these expressions on the same images, so that adding ``not'' moves the label to the other bowl. Most of the negated expressions are reworded with other names for the bowl and the landmarks. The multilingual, three-bowl and VLABench pointers add translated instructions, three-bowl scenes and VLABench frames. For three bowls, a fixed rule first restates each instruction in the words of the pointer's training data, for example as ``the black bowl that is not both next to the plate and behind the ramekin''.

\subsection{Feeding the points to the policy}
\paragraph{X-VLA.}
LIBERO gives each policy two cameras, a fixed front camera and a wrist camera mounted on the gripper. X-VLA-0.9B \citep{xvla2025} encodes the camera views and a prompt and decodes a short sequence of future robot actions, an action chunk, with a flow-matching head. It sees the wrist image as usual, and in place of the front image the same image shifted onto a grey canvas of twice its width so that the current point sits at the centre. The current point is the pick point while the gripper is open. From the median depth around the point and the camera calibration we compute where the point lies in robot coordinates. The gripper position and the actions are then expressed relative to this reference point in the horizontal plane, so the same motion applies wherever the point is on the table. Height stays absolute. Once the policy closes the gripper, the image centre and the reference point switch to the place point. Each action chunk starts with one query for the current point.

\paragraph{\pizf{}.}
\pizf{} \citep{pi2025pi05} reads its prompt with the same vision-language backbone that sees the images, so we keep the model as it is and change only its inputs. Much as PEEK masks its images \citep{zhang2025peek}, we grey out the front image except for three discs around the pick point, the place point and the gripper. The gripper disc sits at the projection of the known gripper position, and coloured rings mark which disc is which. The full wrist image shows the objects of the trained task up close and pulls \pizf{} back to them (Appendix~\ref{app:wrist}), so it stays grey until the gripper disc overlaps the disc of the current point. \pizf{} takes three images and LIBERO provides two, so the third slot shows a 64-pixel crop of the front image around the current point, enlarged. Both points are queried before every action chunk.

\paragraph{VLABench.}
The pointer is queried once, on the first frame, and both policies keep its points for the whole episode. X-VLA lifts each point to a fixed height per task, and both policies see the second camera, \pizf{} without the close-up (Appendix~\ref{app:vlb}). For two of the five tasks, add condiment and select drink, the policies use only the pick point. The fixed prompt of each task names only the object category and the destination.

\subsection{Training}
Both policies are fine-tuned from their released LIBERO checkpoints on LIBERO-Spatial, LIBERO-Object and LIBERO-90 demonstrations. Both \pizf{} and its baseline also train on 300 scripted pick-and-place demonstrations in random layouts. During training the policy receives the pointer's predictions on the training frames. Each baseline is trained for the same number of steps with the same seeds, and receives the instruction instead of the points. X-VLA with \method{} has two additions that its baseline lacks. Half of its approach motions in training are bent by up to 12\,cm, with the wrist view greyed during larger bends, and its action head receives two extra tokens, one for the image centre, where the point lies, and one for the visual features there (Appendix~\ref{app:training}).

\section{Experimental Setup}
\label{sec:setup}

\begin{table*}[t]
  \centering\small
  \setlength{\tabcolsep}{3.1pt}
  \begin{tabular}{l cccc cc c cc cccc}
    \toprule
    & \multicolumn{4}{c}{CF-Spatial} & \multicolumn{2}{c}{CF-Object} & Negation & \multicolumn{2}{c}{LIBERO-PRO$^\dagger$} & \multicolumn{4}{c}{VLABench} \\
    \cmidrule(lr){2-5}\cmidrule(lr){6-7}\cmidrule(lr){8-8}\cmidrule(lr){9-10}\cmidrule(lr){11-14}
    Policy & Succ. & Wrong & Orig. & Both & Succ. & Wrong & Succ. & Plate & Goal & Grasp & Other & Task & Orig. \\
    \midrule
    \multicolumn{14}{l}{\textit{X-VLA}} \\
    Fine-tuned & 7.1 & 54.4 & 96.2 & 6.7 & 0.0 & 70.2 & 0.3 & 0.0 & 31.0 & 16.4 & 66.2 & 11.3 & \textbf{53.3} \\
    \method{} & \textbf{53.0} & \textbf{4.3} & 94.7 & \textbf{48.7} & \textbf{23.3} & \textbf{7.9} & \textbf{83.1} & \textbf{59.0} & \textbf{79.3} & \textbf{28.6} & \textbf{31.3} & 11.4 & 39.3 \\
    Matched data & 18.7 & 37.1 & 97.1 & 17.6 & 0.0 & 67.1 & 5.2 & 19.3 & 24.0 & -- & -- & -- & -- \\
    Warped training & 7.3 & 55.3 & 95.1 & 7.3 & 0.0 & 64.9 & 0.3 & 0.0 & 30.3 & -- & -- & -- & -- \\
    Policy fix & 6.7 & 42.4 & -- & -- & -- & -- & 15.1 & -- & -- & -- & -- & -- & -- \\
    \midrule
    \multicolumn{14}{l}{\textit{\pizf{}}} \\
    Fine-tuned & 20.0 & 56.2 & \textbf{96.9} & 19.6 & 16.7 & 53.3 & 0.3 & 61.3 & 54.7 & 19.0 & 49.7 & 9.4 & 24.7 \\
    \method{} & \textbf{61.4} & \textbf{8.4} & 93.8 & \textbf{61.6} & \textbf{35.9} & \textbf{21.9} & \textbf{80.2} & 63.7 & \textbf{79.7} & \textbf{26.9}$^\dagger$ & \textbf{26.6}$^\dagger$ & \textbf{14.3}$^\dagger$ & 20.7$^\dagger$ \\
    Matched data & 29.3 & 40.4 & 94.9 & 28.2 & 12.7 & 60.0 & 0.6 & 55.7 & 49.0 & -- & -- & -- & -- \\
    Policy fix & 23.3 & 44.2 & -- & -- & -- & -- & 31.2 & -- & -- & -- & -- & -- & -- \\
    \midrule
    Pointer on target & 100.0 & -- & -- & -- & 77.6 & -- & 92.6 & 100.0 & 85.0 & 92.3 & -- & -- & -- \\
    \bottomrule
  \end{tabular}
  \caption{\method{} raises success on counterfactual instructions over the same policy fine-tuned with the instruction (\%). Test sets, three policy seeds pooled. For \method{} and Pointer on target, CF-Spatial and CF-Object Succ.\ and Wrong and Negation also average three pointer seeds (Table~\ref{tab:seed}), and the other columns, Both included, use the first. Both: the original and the counterfactual instruction of a state succeed. Bold: \method{} or its fine-tuned baseline, where the 95\% state-bootstrap interval of their difference excludes zero. Policy fix: TF-CAG on CF-Spatial, rewriting on Negation. Pointer on target: first pick point on the instructed object. Orig.: the original instruction, on 100 further states for VLABench. Grasp, Other: first stable grasp on the instructed or another object. $^\dagger$Also run during development.}
  \label{tab:main}
\end{table*}

\begin{figure*}[t]
  \centering
  \includegraphics[width=\textwidth]{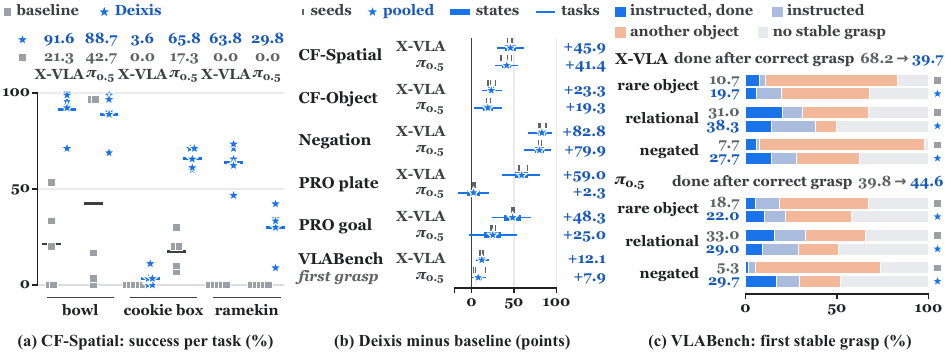}
  \caption{\method{} gains in every policy seed on every measure in (b) and on at least 13 of 15 CF-Spatial tasks, while after a correct first grasp X-VLA with it completes VLABench tasks less often. (a)~CF-Spatial test, 30 baseline or 90 \method{} episodes per point. (b)~Pointer seeds as in Table~\ref{tab:main}, 95\% intervals. (c)~VLABench test, 300 episodes per bar.}
  \label{fig:outcomes}
\end{figure*}

\begin{figure*}[t]
  \centering
  \includegraphics[width=\textwidth]{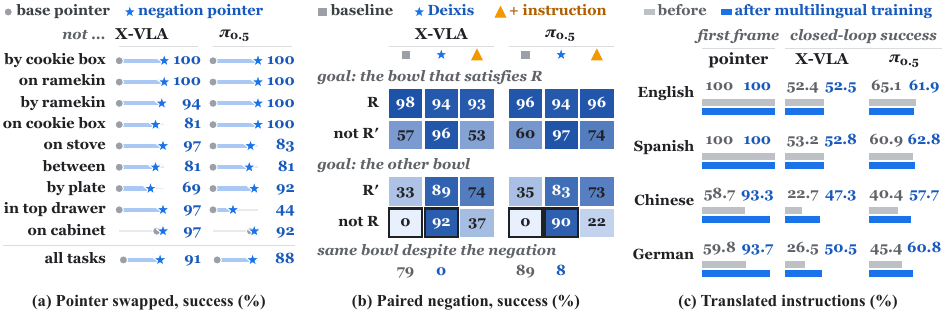}
  \caption{Retraining only the pointer lets policies with unchanged weights follow negated and translated instructions. (a)~\method{} with either pointer on the first negation test set$^\dagger$, 36 episodes per task. (b)~Paired negation test set, where $R$ and $R'$ pick out the two bowls. Both use the first pointer seed before rewording. (c)~Validation states, six instructions per language.}
  \label{fig:edits}
\end{figure*}

\paragraph{Policies.}
Each policy and its baseline, called fine-tuned in the tables, are trained with three seeds (Appendix~\ref{app:training}). The X-VLA baseline follows the released recipe, with actions in the usual absolute frame, and the \pizf{} baseline sees the full camera images. A second baseline, matched data, also trains on 2,970 scripted robot demonstrations in the scenes added to pointer training, sampled as often as the pointer sees these scenes. A third, warped training, gives the X-VLA baseline the bent approach motions of \method{} and no points.
On VLABench we fine-tune the released VLABench checkpoints of X-VLA and \pizf{} on the official VLABench demonstrations, without the X-VLA training extras of Section~\ref{sec:method}. The VLABench pointer is the negation pointer trained further on VLABench frames, some with relational scenes.

\paragraph{Statistics.}
A policy and its baseline run on the same initial states and instructions, and so do the three seeds. We report each difference with 95\% bootstrap intervals that resample initial states or whole tasks and keep the three seeds of a state together (Figure~\ref{fig:outcomes}b, Table~\ref{tab:ci}).

\section{Results}
\label{sec:results}

\subsection{Policies follow the two points}
\label{sec:cf-results}
On the CF-Spatial test states, both policies with \method{} succeed in more than half of the counterfactual episodes and seldom leave a wrong object on the plate (Table~\ref{tab:main}). Both also gain on CF-Object, where the instruction names a grocery item, and on LIBERO-PRO when the goal changes, and X-VLA also when the plate moves. Every gain holds for each policy seed, and outside \pizf{} on LIBERO-PRO the intervals over initial states and over tasks exclude zero (Figure~\ref{fig:outcomes}b).

With the original LIBERO-Spatial instructions, X-VLA matches its baseline and \pizf{} loses about three points. Training the baselines on demonstrations in the scenes added to pointer training closes about a third of the gap at most and almost none of it on negation (Table~\ref{tab:main}, Matched data).

On CF-Spatial both policies solve most bowl tasks (Figure~\ref{fig:outcomes}a, Table~\ref{tab:cf_tasks}). The remaining failures of X-VLA are mostly on the cookie box and those of \pizf{} on the ramekin, two objects that no fine-tuning demonstration picks up. In most of them the first pick point is right and no wrong object reaches the plate.

The two fixes we tested that leave the instruction in the policy recover less than half of the gain (Table~\ref{tab:main}, Policy fix). Training-free counterfactual action guidance \citep[TF-CAG;][]{liberocf2026} lowers the baselines' wrong placements but moves their success by at most four points. Having Qwen3-VL-8B rewrite each negated instruction as an affirmative one helps more, but some rewrites name a wrong place, and the baselines follow even correct affirmative instructions for the other bowl in only about a third of episodes (Table~\ref{tab:e1}). On LIBERO-PRO, \pizf{} with \method{} is within six points of a policy given simulator 3D points, and GAM reports higher success when the goal changes (Table~\ref{tab:pointing}).

On VLABench, the first object grasped is the instructed one more often with \method{} than for the baselines (Table~\ref{tab:main}, Figure~\ref{fig:outcomes}c).\label{sec:vlabench} For \pizf{} this gain comes from the negated instructions, and on relational ones both policies complete fewer tasks (Table~\ref{tab:vlb}). \pizf{} still completes more tasks in total, all of them on the two tasks that use only the pick point. X-VLA completes no more, and fewer with the original instructions. The first point is almost always on the instructed object, but with \method{} more episodes end without a stable grasp, 40\% for X-VLA and 47\% for \pizf{}.

\subsection{Changing only the pointer}
\label{sec:pointer-edits}

\paragraph{Negation.}
\label{sec:negation}
The base pointer marks the bowl that the instruction excludes, and both policies follow the mark (Figure~\ref{fig:method}, bottom). With this pointer both policies fail almost every episode in eight of the nine negation tasks (Figure~\ref{fig:edits}a, Appendix~\ref{app:dev}). With the negation pointer both succeed in about eight of ten episodes, averaged over three pointer seeds (Tables~\ref{tab:main} and~\ref{tab:seed}). Two of the seeds always miss ``not in the top layer of the wooden cabinet''. Eight of the nine instructions pair a relation and a landmark seen in negated pointer training. Both policies follow the ninth less often, in at least 60\% of episodes (Appendix~\ref{app:sets}).

On the paired negation set, a policy that ignores the negation puts the same bowl on the plate twice. This happens in most pairs with the baselines, in none with X-VLA and \method{}, and in about one of twelve with \pizf{} and \method{}$^\dagger$ (Figure~\ref{fig:edits}b).

With a third identical bowl, knowing the excluded bowl no longer settles which one to take. Both policies beat their baselines but succeed in at most about a quarter of episodes. Most instructions there join two relations, unlike any in policy training, and on these \pizf{} does no better than its baseline (Appendix~\ref{app:h1}, Table~\ref{tab:h1}).

\paragraph{Translated instructions.}
\label{sec:lang}
We also retrain the pointer on its training instructions machine-translated into Chinese, Spanish and German. Closed-loop validation success rises in Chinese and German for both policies, and for X-VLA it about doubles in each (Figure~\ref{fig:edits}c). Spanish already works without retraining. Retraining can cost accuracy in English, up to 17.5 points on the first frames of CF-Object (Appendix~\ref{app:dev}).

\subsection{When should the policy read the words?}
\label{sec:keep}
\begin{table}[t]
  \centering\small
  \setlength{\tabcolsep}{4pt}
  \begin{tabular}{ll ccc}
    \toprule
    Training & Test & CF-Spatial & CF-Object & Negation \\
    \midrule
    \multicolumn{5}{l}{\textit{X-VLA with the points}} \\
    fixed & fixed & 52.9 & 26.0 & 90.7 \\
    half fixed & fixed & 51.1 & \textbf{32.0} & 89.5 \\
    half fixed & words & 52.0 & \textbf{36.7} & 89.8 \\
    words & words & 54.7 & \textbf{48.2} & \underline{52.8} \\
    \multicolumn{2}{l}{PEEK-style input} & \underline{42.9} & \underline{0.0} & \underline{10.5} \\
    \midrule
    \multicolumn{5}{l}{\textit{\pizf{} with the points}} \\
    fixed & fixed & 64.4 & 39.1 & 85.8 \\
    half fixed & fixed & 59.8 & 41.3 & 81.8 \\
    half fixed & words & 63.8 & \textbf{45.3} & \underline{59.0} \\
    words & words & 58.9 & 37.6 & \underline{32.1} \\
    \multicolumn{2}{l}{PEEK-style input} & \underline{48.2} & 37.6 & \underline{12.3} \\
    \bottomrule
  \end{tabular}
  \caption{Trained on the words in half of its samples, X-VLA gains on CF-Object and keeps its negation success, which \pizf{} loses when it reads the words (test success, \%). PEEK-style input: the front view masked around the same points, with the words. Three policy seeds, first pointer seed. Negation: second set$^\dagger$, pointer before rewording. Bold, underlined: above or below \method{} (fixed, fixed), 95\% state-bootstrap interval of the difference excluding zero. For half fixed on CF-Object the task intervals include it (Appendix~\ref{app:analysis}).}
  \label{tab:prompt}
\end{table}
To see what the words add to the points, we train two more versions of each policy. One always sees the instruction beside the points. The other sees it in half of the samples and the fixed prompt in the rest, called half fixed, and is tested with either prompt (Table~\ref{tab:prompt}).

Half-fixed training keeps X-VLA's CF-Spatial and negation success. Shown a grocery name, the policy succeeds more often than \method{} and than the same weights tested without the words. \pizf{} also gains on CF-Object, but under negation the same weights succeed over twenty points less often when they are shown the words.

When every training sample carries the instruction, both policies lose success under negation, X-VLA about two fifths and \pizf{} nearly two thirds, and on the paired set both put the excluded bowl on the plate more often (Table~\ref{tab:e1}). The success of X-VLA on CF-Object nearly doubles. It also rises when the first pick point is on the instructed item, so the words help it handle that item (Table~\ref{tab:dropout}).

Input in the style of PEEK \citep{zhang2025peek}, the closest published interface, masks the image around the same points and keeps the instruction (Table~\ref{tab:prompt}). On CF-Spatial it recovers most of the gain. X-VLA even does somewhat better on the bowl tasks than with \method{}, but both policies fall well behind on the cookie box and the ramekin. Under negation both succeed in only about one episode in ten. On CF-Object \pizf{} matches \method{} and X-VLA never succeeds.

\begin{figure}[t]
  \centering
  \includegraphics[width=\columnwidth]{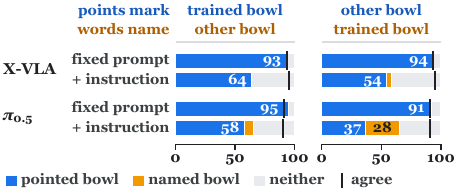}
  \caption{Policies always trained with the instruction place the pointed bowl less often when the words name another one (\%). Ground-truth points, CF-Spatial validation, bowl tasks. Black ticks: points and words agree.}
  \label{fig:trade}
\end{figure}

Policies always trained with the words no longer follow the points alone. When the points mark one bowl and the instruction names the other, they place neither bowl in over a third of episodes (Figure~\ref{fig:trade}).

\subsection{What the gain depends on}
\label{sec:analysis}
\begin{table}[t]
  \centering\scriptsize
  \setlength{\tabcolsep}{2.3pt}
  \begin{tabular}{l cccc cc c}
    \toprule
    & \multicolumn{4}{c}{CF-Spatial} & \multicolumn{2}{c}{CF-Object} & Neg.$^\dagger$ \\
    \cmidrule(lr){2-5}\cmidrule(lr){6-7}\cmidrule(lr){8-8}
    Variant & Succ. & Wrong & Bowl & Other & Succ. & Wrong & Succ. \\
    \midrule
    \multicolumn{8}{l}{\textit{X-VLA}} \\
    \method{} & \textbf{53.6} & 3.9 & \textbf{92.0} & \textbf{34.3} & 25.3 & 10.7 & \textbf{90.7} \\
    \quad ground-truth points & 53.7 & 4.1 & 93.5 & 33.8 & -- & -- & -- \\
    \quad zero-shot pointer & 32.9 & 20.2 & 56.2 & 21.3 & -- & -- & -- \\
    \quad robot-frame actions & 28.6 & 22.5 & 64.7 & 10.6 & -- & -- & -- \\
    \quad no warping & 46.2 & 3.5 & -- & -- & 25.1 & \textbf{9.5} & -- \\
    \quad no point tokens & 45.4 & \textbf{2.6} & -- & -- & \textbf{26.1} & 12.8 & -- \\
    \quad marker only & 24.7 & 46.5 & -- & -- & 0.0 & 96.9 & -- \\
    Fine-tuned & 6.4 & 52.7 & 18.7 & 0.3 & 0.0 & 69.4 & 0.0 \\
    \midrule
    \multicolumn{8}{l}{\textit{\pizf{}}} \\
    \method{} & \textbf{64.5} & \textbf{9.1} & \textbf{91.3} & \textbf{51.1} & \textbf{37.9} & \textbf{25.3} & \textbf{88.0} \\
    \quad ground-truth points & 63.3 & 8.8 & 90.7 & 49.7 & -- & -- & -- \\
    \quad zero-shot pointer & 44.7 & 22.9 & 53.7 & 40.2 & -- & -- & -- \\
    \quad without close-up & 56.4 & 10.6 & 86.7 & 41.3 & 20.6 & 30.0 & 77.2 \\
    Fine-tuned & 19.6 & 55.8 & 42.2 & 8.3 & 16.8 & 55.7 & 0.0 \\
    \midrule
    \multicolumn{8}{l}{\textit{Scripted controller on the two points$^\S$}} \\
    pointer & 44.8 & 0.2 & 37.5 & 48.5 & -- & -- & -- \\
    ground-truth points & 45.2 & 0.0 & 39.0 & 48.3 & -- & -- & -- \\
    \bottomrule
  \end{tabular}
  \caption{On CF-Spatial the learned pointer matches ground-truth points, and each policy needs its input changes (\%). Validation states and the first negation set, three seeds pooled ($^\S$one run). Indented rows are variants of \method{} (Appendix~\ref{app:analysis}). Marker only draws the point on the full image and also uses robot-frame actions. Negation uses the pointer before its negated expressions were reworded. Bowl, Other: the five bowl tasks and the other ten. Bold: best without ground-truth points. $^\dagger$Also run during development.}
  \label{tab:ablate}
\end{table}
On CF-Spatial, replacing the trained pointer with ground-truth points changes success by at most 1.2 points (Table~\ref{tab:ablate}). Qwen3-VL-8B as a zero-shot pointer loses much of the gain, mostly on the relational bowl tasks.

\begin{figure}[t]
  \centering
  \includegraphics[width=\columnwidth]{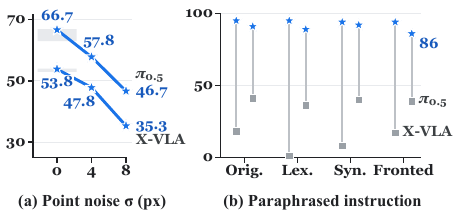}
  \caption{Success (\%) under point noise and paraphrases, CF-Spatial validation, policy seed 0. (b)~Bowl tasks, new words (Lex.), syntax (Syn.), or the relation first. Grey: two noiseless runs. Squares: baselines.}
  \label{fig:robust}
\end{figure}

With actions in the usual robot frame, X-VLA loses about half of its CF-Spatial success. Replacing its centred view as well, by the full image with a marker on the point, doubles its wrong placements. \pizf{} loses about half of its CF-Object success without the close-up. On CF-Spatial a scripted controller given the same points succeeds less often than either policy overall, but more often than X-VLA on the cookie box and the ramekin. Success falls gradually under point noise and stays within five points under paraphrases (Figure~\ref{fig:robust}).

\section{Related Work}
\label{sec:related}

\paragraph{Vision-language-action models.}
VLAs map an instruction and camera images to robot actions with a pretrained vision-language backbone \citep{brohan2023rt2,kim2024openvla,black2024pi0,pi2025pi05,xvla2025}. Some add 3D information or an intermediate plan \citep{qu2025spatialvla,belkhale2024rth,zawalski2024ecot,shridhar2022peract,goyal2024rvt2,ke2024diffuseractor}. In all of them the words enter the network that acts.

\paragraph{Do VLAs use the instruction?}
Fine-tuned policies keep acting when the instruction is corrupted, removed or contradicts the scene \citep{liberopro2025,liberoplus2025,zhang2026icbench,zhao2026instructmove}, and often fail when it asks for something new \citep{liberocf2026,hou2026langgap,emukpere2026brittle}. The instructed target is decodable from a policy that ignores it \citep{jiang2026encoded} and competes with the trained behaviour \citep{ji2026beyond,chen2026ect,zhang2026seeing}, and choosing a target fails differently from handling it \citep{chavan2026whatmatters}. Proposed fixes keep the instruction in the VLA, through test-time guidance \citep{liberocf2026}, counterfactual data \citep{yang2026craft,chen2026ect,glossop2025cast,kondoh2026counteralign}, attention recalibration \citep{zhang2026icbench} or flatter minima \citep{zhang2026flatness}.

\paragraph{Points, boxes and masks as policy inputs.}
Passing grounding to a policy or motion planner as points, boxes, masks or traces is an established design \citep{zhu2022viola,jiang2023vima,sundaresan2023kite,stone2023moo,gu2024rttrajectory,moka2024,huang2024rekep,tracevla2024,hamster2025,molmoact2025,yuan2025embodiedr1,wang2026vpvla,zhang2026gam,chen2026pointingvla,tang2025kalie,huang2025roboground,mirjalili2026arro}, with marks from pointing or grounding models \citep{robopoint2024,deitke2025molmo,liu2024groundingdino}, and pointing ties a referent to an action without describing it \citep{ballard1997deictic}. Closest to ours, PEEK shows the policy only the neighbourhoods of predicted points \citep{zhang2025peek}, \citet{yu2025pointvla} fine-tune \pizf{} partly on an action word plus a box, and \citet{tsai2026point3d} feed pick and place points, ground truth in simulation, to the action head. MOO and the released GAM also keep the object name out of the action model \citep{stone2023moo,zhang2026gam}, and modular systems split grounding or planning from control \citep{shridhar2021cliport,huang2023voxposer,shi2025hirobot,chen2026steerable,ren2026disc}. We retrain only the pointer to extend the language of a fixed policy, and measure what words add.

\paragraph{Reference and negation.}
Compositional and spatial benchmarks test language a bag of words cannot resolve \citep{chen2020copsref,wu2021reascan,akula2020words,liu2024finecops,thrush2022winoground,liu2023vsr,kamath2023whatsup,zhou2025roborefer}. Language and vision-language models often ignore negation \citep{ettinger2020bert,kassner2020negated,truong2023naysayers,dobreva2021negation,alhamoud2025negbench,zhang2025negvqa,singh2025conclip}. NegaAlign adds trained layers to a frozen VLA that reads the words \citep{li2026negaalign}. Non-English text hurts VLMs and VLAs \citep{liu2021marvl,dong2026whenlanguage}.

\section{Conclusion}
\label{sec:conclusion}

Two VLA policies that repeated the trained motion follow counterfactual instructions far more often when two points carry the instruction, and retraining the pointer alone extends the language they follow. Reading the words as well helps X-VLA with grocery items and hurts \pizf{} under negation.

\section*{Limitations}

All experiments run in simulation, on LIBERO and VLABench, and cover pick-and-place instructions, with \method{} applied to two VLA policies. The pointer learns from simulator masks of the same scene families, and the closed-loop runs use one to three training seeds per pointer. On LIBERO the instructions vary the object to pick, and the destination they name stays the plate or the basket within a test set, so choosing between destinations is not tested there. When the pointer marks the wrong object, the policy has no other access to the instruction and acts on the mark. By default the pointer is queried on LIBERO before every action chunk, which takes most of the time of a \pizf{} episode. Two queries per episode run about three times faster and lose about six points on the second negation set (Table~\ref{tab:cost}). \method{} passes one pick point and one place point, so instructions that involve several objects or say how an object should be handled need a richer pointer output. Both inputs need a calibrated front camera, and the X-VLA input also a depth image to place the point in 3D. On VLABench the counterfactual task success of X-VLA with \method{} does not differ measurably from that of its baseline. The pointer often misses mahjong tiles and playing cards that differ only by their printed symbol, and we evaluate the policies on five tasks without such objects.

\bibliography{custom}

\begin{thebibliography}{83}
\providecommand{\natexlab}[1]{#1}

\bibitem[{Akula et~al.(2020)Akula, Gella, Al-Onaizan, Zhu, and Reddy}]{akula2020words}
Arjun Akula, Spandana Gella, Yaser Al-Onaizan, Song-Chun Zhu, and Siva Reddy. 2020.
\newblock \href {https://doi.org/10.18653/v1/2020.acl-main.586} {Words aren{'}t enough, their order matters: On the robustness of grounding visual referring expressions}.
\newblock In \emph{Proceedings of the 58th Annual Meeting of the Association for Computational Linguistics}, pages 6555--6565, Online. Association for Computational Linguistics.

\bibitem[{Alhamoud et~al.(2025)Alhamoud, Alshammari, Tian, Li, Torr, Kim, and Ghassemi}]{alhamoud2025negbench}
Kumail Alhamoud, Shaden Alshammari, Yonglong Tian, Guohao Li, Philip Torr, Yoon Kim, and Marzyeh Ghassemi. 2025.
\newblock \href {https://arxiv.org/abs/2501.09425} {Vision-language models do not understand negation}.
\newblock In \emph{Proceedings of the IEEE/CVF Conference on Computer Vision and Pattern Recognition (CVPR)}.

\bibitem[{Bai et~al.(2025)Bai, Cai, Chen, Chen, Chen, Cheng, Deng, Ding, Gao, Ge, Ge, Guo, Huang, Huang, Huang, Hui, Jiang, Li, Li, Li, Li, Lin, Lin, Liu, Liu, Liu, Liu, Liu, Liu, Lu, Luo, Lv, Men, Meng, Ren, Ren, Song, Sun, Tang, Tu, Wan, Wang, Wang, Wang, Wang, Xie, Xu, Xu, Xu, Yang, Yang, Yang, Yang, Yu, Zhang, Zhang, Zhang, Zheng, Zhong, Zhou, Zhou, Zhou, Zhu, and Zhu}]{qwen3vl2025}
Shuai Bai, Yuxuan Cai, Ruizhe Chen, Keqin Chen, Xionghui Chen, Zesen Cheng, Lianghao Deng, Wei Ding, Chang Gao, Chunjiang Ge, Wenbin Ge, Zhifang Guo, Qidong Huang, Jie Huang, Fei Huang, Binyuan Hui, Shutong Jiang, Zhaohai Li, Mingsheng Li, and 45 others. 2025.
\newblock {Qwen3-VL} technical report.
\newblock \emph{arXiv preprint arXiv:2511.21631}.

\bibitem[{Ballard et~al.(1997)Ballard, Hayhoe, Pook, and Rao}]{ballard1997deictic}
Dana~H. Ballard, Mary~M. Hayhoe, Polly~K. Pook, and Rajesh P.~N. Rao. 1997.
\newblock \href {https://doi.org/10.1017/S0140525X97001611} {Deictic codes for the embodiment of cognition}.
\newblock \emph{Behavioral and Brain Sciences}, 20(4).

\bibitem[{Belkhale et~al.(2024)Belkhale, Ding, Xiao, Sermanet, Vuong, Tompson, Chebotar, Dwibedi, and Sadigh}]{belkhale2024rth}
Suneel Belkhale, Tianli Ding, Ted Xiao, Pierre Sermanet, Quan Vuong, Jonathan Tompson, Yevgen Chebotar, Debidatta Dwibedi, and Dorsa Sadigh. 2024.
\newblock \href {https://arxiv.org/abs/2403.01823} {{RT-H}: Action hierarchies using language}.
\newblock In \emph{Robotics: Science and Systems (RSS)}.

\bibitem[{Black et~al.(2025)Black, Brown, Driess, Esmail, Equi, Finn, Fusai, Groom, Hausman, Ichter, Jakubczak, Jones, Ke, Levine, Li-Bell, Mothukuri, Nair, Pertsch, Shi, Tanner, Vuong, Walling, Wang, and Zhilinsky}]{black2024pi0}
Kevin Black, Noah Brown, Danny Driess, Adnan Esmail, Michael Equi, Chelsea Finn, Niccolo Fusai, Lachy Groom, Karol Hausman, Brian Ichter, Szymon Jakubczak, Tim Jones, Liyiming Ke, Sergey Levine, Adrian Li-Bell, Mohith Mothukuri, Suraj Nair, Karl Pertsch, Lucy~Xiaoyang Shi, and 5 others. 2025.
\newblock \href {https://arxiv.org/abs/2410.24164} {$\pi_0$: A vision-language-action flow model for general robot control}.
\newblock In \emph{Robotics: Science and Systems (RSS)}.

\bibitem[{Brohan et~al.(2023)Brohan, Brown, Carbajal, Chebotar, Chen, Choromanski, Ding, Driess, Dubey, Finn, Florence, Fu, Arenas, Gopalakrishnan, Han, Hausman, Herzog, Hsu, Ichter, Irpan, Joshi, Julian, Kalashnikov, Kuang, Leal, Lee, Lee, Levine, Lu, Michalewski, Mordatch, Pertsch, Rao, Reymann, Ryoo, Salazar, Sanketi, Sermanet, Singh, Singh, Soricut, Tran, Vanhoucke, Vuong, Wahid, Welker, Wohlhart, Wu, Xia, Xiao, Xu, Xu, Yu, and Zitkovich}]{brohan2023rt2}
Anthony Brohan, Noah Brown, Justice Carbajal, Yevgen Chebotar, Xi~Chen, Krzysztof Choromanski, Tianli Ding, Danny Driess, Avinava Dubey, Chelsea Finn, Pete Florence, Chuyuan Fu, Montse~Gonzalez Arenas, Keerthana Gopalakrishnan, Kehang Han, Karol Hausman, Alexander Herzog, Jasmine Hsu, Brian Ichter, and 35 others. 2023.
\newblock \href {https://arxiv.org/abs/2307.15818} {{RT-2}: Vision-language-action models transfer web knowledge to robotic control}.
\newblock In \emph{Conference on Robot Learning (CoRL)}.

\bibitem[{Chavan et~al.(2026)Chavan, Xie, Shi, Heimann, Haninger, and Kr{\"u}ger}]{chavan2026whatmatters}
Vivek Chavan, Pengtao Xie, Yahuan Shi, Oliver Heimann, Kevin Haninger, and J{\"o}rg Kr{\"u}ger. 2026.
\newblock What matters, when? diagnosing and improving conditional visual grounding in visuomotor imitation policies.
\newblock \emph{arXiv preprint arXiv:2609.05376}.

\bibitem[{Chen et~al.(2026{\natexlab{a}})Chen, Hou, Chen, Chen, Cai, Sun, and Lee}]{chen2026ect}
Hung-Jen Chen, Yu-Hsun Hou, Yan-Hong Chen, Yan-Fu Chen, Binghua Cai, Min Sun, and Chun-Yi Lee. 2026{\natexlab{a}}.
\newblock When instructions retrieve trajectories: Diagnosing and mitigating generalization failures in {VLA} models.
\newblock \emph{arXiv preprint arXiv:2609.39971}.

\bibitem[{Chen et~al.(2026{\natexlab{b}})Chen, Bhatia, Glossop, Mathihalli, Doshi, Tang, Driess, Pertsch, and Levine}]{chen2026steerable}
William Chen, Jagdeep~Singh Bhatia, Catherine Glossop, Nikhil Mathihalli, Ria Doshi, Andy Tang, Danny Driess, Karl Pertsch, and Sergey Levine. 2026{\natexlab{b}}.
\newblock \href {https://arxiv.org/abs/2602.13193} {Steerable vision-language-action policies for embodied reasoning and hierarchical control}.
\newblock In \emph{Robotics: Science and Systems (RSS)}.

\bibitem[{Chen et~al.(2026{\natexlab{c}})Chen, Li, Zhou, Chen, Wang, and Zhu}]{chen2026pointingvla}
Xiwen Chen, Zelin Li, Zhiruo Zhou, Huiming Chen, Chenwei Wang, and Xiaojun Zhu. 2026{\natexlab{c}}.
\newblock Pointing-{VLA}: Typed spatial grounding interfaces for vision-language-action manipulation.
\newblock \emph{arXiv preprint arXiv:2608.23138}.

\bibitem[{Chen et~al.(2020)Chen, Wang, Ma, Wong, and Wu}]{chen2020copsref}
Zhenfang Chen, Peng Wang, Lin Ma, Kwan-Yee~K. Wong, and Qi~Wu. 2020.
\newblock \href {https://doi.org/10.1109/CVPR42600.2020.01010} {{Cops-Ref}: A new dataset and task on compositional referring expression comprehension}.
\newblock In \emph{Proceedings of the IEEE/CVF Conference on Computer Vision and Pattern Recognition (CVPR)}, pages 10083--10092.

\bibitem[{Deitke et~al.(2025)Deitke, Clark, Lee, Tripathi, Yang, Park, Salehi, Muennighoff, Lo, Soldaini et~al.}]{deitke2025molmo}
Matt Deitke, Christopher Clark, Sangho Lee, Rohun Tripathi, Yue Yang, Jae~Sung Park, Mohammadreza Salehi, Niklas Muennighoff, Kyle Lo, Luca Soldaini, et~al. 2025.
\newblock \href {https://arxiv.org/abs/2409.17146} {Molmo and {PixMo}: Open weights and open data for state-of-the-art vision-language models}.
\newblock In \emph{Proceedings of the IEEE/CVF Conference on Computer Vision and Pattern Recognition (CVPR)}, pages 91--104.

\bibitem[{Dobreva and Keller(2021)}]{dobreva2021negation}
Radina Dobreva and Frank Keller. 2021.
\newblock Investigating negation in pre-trained vision-and-language models.
\newblock In \emph{Proceedings of the Fourth BlackboxNLP Workshop on Analyzing and Interpreting Neural Networks for NLP}.

\bibitem[{Dong et~al.(2026)Dong, Han, Niu, Zhu, and Che}]{dong2026whenlanguage}
Xuan Dong, Zhe Han, Tianhao Niu, Qingfu Zhu, and Wanxiang Che. 2026.
\newblock \href {https://arxiv.org/abs/2606.11906} {When does language matter? multilingual instructions reveal step-wise language sensitivity in vision-language-action models}.
\newblock In \emph{Proceedings of the Annual Meeting of the Association for Computational Linguistics (ACL)}.

\bibitem[{Emukpere et~al.(2026)Emukpere, Deffayet, and Renders}]{emukpere2026brittle}
David Emukpere, Romain Deffayet, and Jean-Michel Renders. 2026.
\newblock Robust skills, brittle grounding: Diagnosing restricted generalization in vision-language action policies via multi-object picking.
\newblock \emph{arXiv preprint arXiv:2602.24143}.

\bibitem[{Ettinger(2020)}]{ettinger2020bert}
Allyson Ettinger. 2020.
\newblock \href {https://doi.org/10.1162/tacl_a_00298} {What {BERT} is not: Lessons from a new suite of psycholinguistic diagnostics for language models}.
\newblock \emph{Transactions of the Association for Computational Linguistics}, 8:34--48.

\bibitem[{Fang et~al.(2026)Fang, Feng, Jing, Liu, Yang, Wei, Szafir, and Ding}]{liberocf2026}
Yu~Fang, Yuchun Feng, Dong Jing, Jiaqi Liu, Yue Yang, Zhenyu Wei, Daniel Szafir, and Mingyu Ding. 2026.
\newblock \href {https://arxiv.org/abs/2602.17659} {When vision overrides language: Evaluating and mitigating counterfactual failures in {VLAs}}.
\newblock In \emph{Conference on Robot Learning (CoRL)}.

\bibitem[{Fei et~al.(2026)Fei, Wang, Shi, Dai, Cai, Qian, Ji, He, Zhang, Fei, Fu, Gong, and Qiu}]{liberoplus2025}
Senyu Fei, Siyin Wang, Junhao Shi, Zihao Dai, Jikun Cai, Pengfang Qian, Li~Ji, Xinzhe He, Shiduo Zhang, Zhaoye Fei, Jinlan Fu, Jingjing Gong, and Xipeng Qiu. 2026.
\newblock \href {https://arxiv.org/abs/2510.13626} {{LIBERO-Plus}: A progressive robustness benchmark for visual-language-action models}.
\newblock In \emph{Proceedings of the IEEE/CVF Conference on Computer Vision and Pattern Recognition (CVPR)}.

\bibitem[{Gardner et~al.(2020)Gardner, Artzi, Basmova, Berant, Bogin, Chen, Dasigi, Dua, Elazar, Gottumukkala, Gupta, Hajishirzi, Ilharco, Khashabi, Lin, Liu, Liu, Mulcaire, Ning, Singh, Smith, Subramanian, Tsarfaty, Wallace, Zhang, and Zhou}]{gardner2020contrast}
Matt Gardner, Yoav Artzi, Victoria Basmova, Jonathan Berant, Ben Bogin, Sihao Chen, Pradeep Dasigi, Dheeru Dua, Yanai Elazar, Ananth Gottumukkala, Nitish Gupta, Hanna Hajishirzi, Gabriel Ilharco, Daniel Khashabi, Kevin Lin, Jiangming Liu, Nelson~F. Liu, Phoebe Mulcaire, Qiang Ning, and 7 others. 2020.
\newblock \href {https://arxiv.org/abs/2004.02709} {Evaluating models' local decision boundaries via contrast sets}.
\newblock In \emph{Findings of the Association for Computational Linguistics: EMNLP 2020}.

\bibitem[{Glossop et~al.(2025)Glossop, Chen, Bhorkar, Shah, and Levine}]{glossop2025cast}
Catherine Glossop, William Chen, Arjun Bhorkar, Dhruv Shah, and Sergey Levine. 2025.
\newblock {CAST}: Counterfactual labels improve instruction following in vision-language-action models.
\newblock \emph{arXiv preprint arXiv:2508.13446}.

\bibitem[{Goyal et~al.(2024)Goyal, Blukis, Xu, Guo, Chao, and Fox}]{goyal2024rvt2}
Ankit Goyal, Valts Blukis, Jie Xu, Yijie Guo, Yu-Wei Chao, and Dieter Fox. 2024.
\newblock \href {https://doi.org/10.15607/RSS.2024.XX.055} {{RVT-2}: Learning precise manipulation from few demonstrations}.
\newblock In \emph{Proceedings of Robotics: Science and Systems}, Delft, Netherlands.

\bibitem[{Gu et~al.(2024)Gu, Kirmani, Wohlhart, Lu, Gonzalez~Arenas, Rao, Yu, Fu, Gopalakrishnan, Xu, Sundaresan, Xu, Su, Hausman, Finn, Vuong, and Xiao}]{gu2024rttrajectory}
Jiayuan Gu, Sean Kirmani, Paul Wohlhart, Yao Lu, Montserrat Gonzalez~Arenas, Kanishka Rao, Wenhao Yu, Chuyuan Fu, Keerthana Gopalakrishnan, Zhuo Xu, Priya Sundaresan, Peng Xu, Hao Su, Karol Hausman, Chelsea Finn, Quan Vuong, and Ted Xiao. 2024.
\newblock \href {https://arxiv.org/abs/2311.01977} {{RT-Trajectory}: Robotic task generalization via hindsight trajectory sketches}.
\newblock In \emph{International Conference on Learning Representations (ICLR)}.

\bibitem[{Hou and Zhao(2026)}]{hou2026langgap}
Yuchen Hou and Lin Zhao. 2026.
\newblock {LangGap}: Diagnosing and closing the language gap in vision-language-action models.
\newblock \emph{arXiv preprint arXiv:2603.00592}.

\bibitem[{Huang et~al.(2025)Huang, Chen, Chen, Li, Han, Wang, Wang, Pang, and Zhao}]{huang2025roboground}
Haifeng Huang, Xinyi Chen, Yilun Chen, Hao Li, Xiaoshen Han, Zehan Wang, Tai Wang, Jiangmiao Pang, and Zhou Zhao. 2025.
\newblock {RoboGround}: Robotic manipulation with grounded vision-language priors.
\newblock In \emph{Proceedings of the IEEE/CVF Conference on Computer Vision and Pattern Recognition (CVPR)}.

\bibitem[{Huang et~al.(2024)Huang, Wang, Li, Zhang, and Fei-Fei}]{huang2024rekep}
Wenlong Huang, Chen Wang, Yunzhu Li, Ruohan Zhang, and Li~Fei-Fei. 2024.
\newblock {ReKep}: Spatio-temporal reasoning of relational keypoint constraints for robotic manipulation.
\newblock In \emph{Proceedings of the 8th Conference on Robot Learning (CoRL)}.

\bibitem[{Huang et~al.(2023)Huang, Wang, Zhang, Li, Wu, and Fei-Fei}]{huang2023voxposer}
Wenlong Huang, Chen Wang, Ruohan Zhang, Yunzhu Li, Jiajun Wu, and Li~Fei-Fei. 2023.
\newblock {VoxPoser}: Composable {3D} value maps for robotic manipulation with language models.
\newblock In \emph{Proceedings of The 7th Conference on Robot Learning}, volume 229 of \emph{Proceedings of Machine Learning Research}, pages 540--562. PMLR.

\bibitem[{Ji et~al.(2026)Ji, Chen, Zhang, Ding, Dai, Ju, Tang, Liu, Dou, and Liu}]{ji2026beyond}
Bokai Ji, Jiapeng Chen, Yi~Zhang, Zeyuan Ding, Yong Dai, Xiaozhu Ju, Jian Tang, Lemao Liu, Dejing Dou, and Yong Liu. 2026.
\newblock Beyond linear decodability: Understanding and improving instruction following in world action models.
\newblock \emph{arXiv preprint arXiv:2611.27401}.

\bibitem[{Jiang et~al.(2026)Jiang, Cao, He, Deng, Wu, Sun, Wang, Zhang, Zheng, Song, Luo, and Luo}]{jiang2026encoded}
Shaohan Jiang, Jiahang Cao, Qiduo He, Fengting Deng, Kun Wu, Jingkai Sun, Jiaxu Wang, Qiang Zhang, Qihao Zheng, Chunfeng Song, Ping Luo, and Andrew~F. Luo. 2026.
\newblock Encoded but not in control: Revealing the grounding gap in vision-language robot policies.
\newblock \emph{arXiv preprint arXiv:2610.06235}.

\bibitem[{Jiang et~al.(2023)Jiang, Gupta, Zhang, Wang, Dou, Chen, Fei-Fei, Anandkumar, Zhu, and Fan}]{jiang2023vima}
Yunfan Jiang, Agrim Gupta, Zichen Zhang, Guanzhi Wang, Yongqiang Dou, Yanjun Chen, Li~Fei-Fei, Anima Anandkumar, Yuke Zhu, and Linxi Fan. 2023.
\newblock {VIMA}: General robot manipulation with multimodal prompts.
\newblock In \emph{Proceedings of the 40th International Conference on Machine Learning (ICML)}.

\bibitem[{Kamath et~al.(2023)Kamath, Hessel, and Chang}]{kamath2023whatsup}
Amita Kamath, Jack Hessel, and Kai-Wei Chang. 2023.
\newblock \href {https://doi.org/10.18653/v1/2023.emnlp-main.568} {What{'}s ``up'' with vision-language models? investigating their struggle with spatial reasoning}.
\newblock In \emph{Proceedings of the 2023 Conference on Empirical Methods in Natural Language Processing}, pages 9161--9175, Singapore. Association for Computational Linguistics.

\bibitem[{Kassner and Sch{\"u}tze(2020)}]{kassner2020negated}
Nora Kassner and Hinrich Sch{\"u}tze. 2020.
\newblock \href {https://doi.org/10.18653/v1/2020.acl-main.698} {Negated and misprimed probes for pretrained language models: Birds can talk, but cannot fly}.
\newblock In \emph{Proceedings of the 58th Annual Meeting of the Association for Computational Linguistics}, pages 7811--7818, Online. Association for Computational Linguistics.

\bibitem[{Kaushik et~al.(2020)Kaushik, Hovy, and Lipton}]{kaushik2020cad}
Divyansh Kaushik, Eduard Hovy, and Zachary~C. Lipton. 2020.
\newblock \href {https://arxiv.org/abs/1909.12434} {Learning the difference that makes a difference with counterfactually-augmented data}.
\newblock In \emph{International Conference on Learning Representations (ICLR)}.

\bibitem[{Kazemzadeh et~al.(2014)Kazemzadeh, Ordonez, Matten, and Berg}]{kazemzadeh2014referitgame}
Sahar Kazemzadeh, Vicente Ordonez, Mark Matten, and Tamara Berg. 2014.
\newblock {ReferItGame}: Referring to objects in photographs of natural scenes.
\newblock In \emph{Proceedings of the 2014 Conference on Empirical Methods in Natural Language Processing}, pages 787--798.

\bibitem[{Ke et~al.(2025)Ke, Gkanatsios, and Fragkiadaki}]{ke2024diffuseractor}
Tsung-Wei Ke, Nikolaos Gkanatsios, and Katerina Fragkiadaki. 2025.
\newblock {3D} diffuser actor: Policy diffusion with {3D} scene representations.
\newblock In \emph{Proceedings of The 8th Conference on Robot Learning}, volume 270 of \emph{Proceedings of Machine Learning Research}, pages 1949--1974. PMLR.

\bibitem[{Kim et~al.(2025)Kim, Finn, and Liang}]{kim2025oft}
Moo~Jin Kim, Chelsea Finn, and Percy Liang. 2025.
\newblock \href {https://arxiv.org/abs/2502.19645} {Fine-tuning vision-language-action models: Optimizing speed and success}.
\newblock In \emph{Robotics: Science and Systems (RSS)}.

\bibitem[{Kim et~al.(2024)Kim, Pertsch, Karamcheti, Xiao, Balakrishna, Nair, Rafailov, Foster, Lam, Sanketi, Vuong, Kollar, Burchfiel, Tedrake, Sadigh, Levine, Liang, and Finn}]{kim2024openvla}
Moo~Jin Kim, Karl Pertsch, Siddharth Karamcheti, Ted Xiao, Ashwin Balakrishna, Suraj Nair, Rafael Rafailov, Ethan Foster, Grace Lam, Pannag Sanketi, Quan Vuong, Thomas Kollar, Benjamin Burchfiel, Russ Tedrake, Dorsa Sadigh, Sergey Levine, Percy Liang, and Chelsea Finn. 2024.
\newblock \href {https://arxiv.org/abs/2406.09246} {{OpenVLA}: An open-source vision-language-action model}.
\newblock In \emph{Conference on Robot Learning (CoRL)}.

\bibitem[{Kondoh et~al.(2026)Kondoh, Ota, Kanezaki, and Wu}]{kondoh2026counteralign}
Haru Kondoh, Kei Ota, Asako Kanezaki, and Yueh-Hua Wu. 2026.
\newblock Counteralign: Counterfactual supervision for vision-language-action models.
\newblock \emph{arXiv preprint arXiv:2608.21740}.

\bibitem[{Lee et~al.(2025)Lee, Duan, Fang, Deng, Liu, Li, Fang, Zhang, Wang, Lee, Han, Pumacay, Wu, Hendrix, Farley, VanderBilt, Farhadi, Fox, and Krishna}]{molmoact2025}
Jason Lee, Jiafei Duan, Haoquan Fang, Yuquan Deng, Shuo Liu, Boyang Li, Bohan Fang, Jieyu Zhang, Yi~Ru Wang, Sangho Lee, Winson Han, Wilbert Pumacay, Angelica Wu, Rose Hendrix, Karen Farley, Eli VanderBilt, Ali Farhadi, Dieter Fox, and Ranjay Krishna. 2025.
\newblock {MolmoAct}: Action reasoning models that can reason in space.
\newblock \emph{arXiv preprint arXiv:2508.07917}.

\bibitem[{Li et~al.(2026)Li, Sun, Cheng, Ren, and Cong}]{li2026negaalign}
Fazeng Li, Gan Sun, Hao Cheng, Weihong Ren, and Yang Cong. 2026.
\newblock Tell robot what not to do: A negation understanding perspective.
\newblock \emph{arXiv preprint arXiv:2610.11952}.

\bibitem[{Li et~al.(2025)Li, Deng, Zhang, Jang, Memmel, Yu, Garrett, Ramos, Fox, Li, Gupta, and Goyal}]{hamster2025}
Yi~Li, Yuquan Deng, Jesse Zhang, Joel Jang, Marius Memmel, Raymond Yu, Caelan~Reed Garrett, Fabio Ramos, Dieter Fox, Anqi Li, Abhishek Gupta, and Ankit Goyal. 2025.
\newblock \href {https://arxiv.org/abs/2502.05485} {{HAMSTER}: Hierarchical action models for open-world robot manipulation}.
\newblock In \emph{International Conference on Learning Representations (ICLR)}.

\bibitem[{Liu et~al.(2023{\natexlab{a}})Liu, Zhu, Gao, Feng, Liu, Zhu, and Stone}]{liu2023libero}
Bo~Liu, Yifeng Zhu, Chongkai Gao, Yihao Feng, Qiang Liu, Yuke Zhu, and Peter Stone. 2023{\natexlab{a}}.
\newblock \href {https://arxiv.org/abs/2306.03310} {{LIBERO}: Benchmarking knowledge transfer for lifelong robot learning}.
\newblock In \emph{Advances in Neural Information Processing Systems (Datasets and Benchmarks Track)}.

\bibitem[{Liu et~al.(2024{\natexlab{a}})Liu, Fang, Abbeel, and Levine}]{moka2024}
Fangchen Liu, Kuan Fang, Pieter Abbeel, and Sergey Levine. 2024{\natexlab{a}}.
\newblock \href {https://arxiv.org/abs/2403.03174} {{MOKA}: Open-world robotic manipulation through mark-based visual prompting}.
\newblock In \emph{Robotics: Science and Systems (RSS)}.

\bibitem[{Liu et~al.(2021)Liu, Bugliarello, Ponti, Reddy, Collier, and Elliott}]{liu2021marvl}
Fangyu Liu, Emanuele Bugliarello, Edoardo~Maria Ponti, Siva Reddy, Nigel Collier, and Desmond Elliott. 2021.
\newblock Visually grounded reasoning across languages and cultures.
\newblock In \emph{Proceedings of the 2021 Conference on Empirical Methods in Natural Language Processing}.

\bibitem[{Liu et~al.(2023{\natexlab{b}})Liu, Emerson, and Collier}]{liu2023vsr}
Fangyu Liu, Guy Emerson, and Nigel Collier. 2023{\natexlab{b}}.
\newblock \href {https://doi.org/10.1162/tacl_a_00566} {Visual spatial reasoning}.
\newblock \emph{Transactions of the Association for Computational Linguistics}, 11:635--651.

\bibitem[{Liu et~al.(2024{\natexlab{b}})Liu, Yang, Li, and Wang}]{liu2024finecops}
Junzhuo Liu, Xuzheng Yang, Weiwei Li, and Peng Wang. 2024{\natexlab{b}}.
\newblock {FineCops-Ref}: A new dataset and task for fine-grained compositional referring expression comprehension.
\newblock In \emph{Proceedings of the 2024 Conference on Empirical Methods in Natural Language Processing}.

\bibitem[{Liu et~al.(2024{\natexlab{c}})Liu, Zeng, Ren, Li, Zhang, Yang, Jiang, Li, Yang, Su, Zhu, and Zhang}]{liu2024groundingdino}
Shilong Liu, Zhaoyang Zeng, Tianhe Ren, Feng Li, Hao Zhang, Jie Yang, Qing Jiang, Chunyuan Li, Jianwei Yang, Hang Su, Jun Zhu, and Lei Zhang. 2024{\natexlab{c}}.
\newblock \href {https://doi.org/10.1007/978-3-031-72970-6_3} {Grounding {DINO}: Marrying {DINO} with grounded pre-training for open-set object detection}.
\newblock In \emph{European Conference on Computer Vision (ECCV)}, volume 15105 of \emph{Lecture Notes in Computer Science}.

\bibitem[{Mao et~al.(2016)Mao, Huang, Toshev, Camburu, Yuille, and Murphy}]{mao2016generation}
Junhua Mao, Jonathan Huang, Alexander Toshev, Oana Camburu, Alan Yuille, and Kevin Murphy. 2016.
\newblock Generation and comprehension of unambiguous object descriptions.
\newblock In \emph{Proceedings of the IEEE Conference on Computer Vision and Pattern Recognition}, pages 11--20.

\bibitem[{Mirjalili et~al.(2026)Mirjalili, J{\"u}lg, Walter, and Burgard}]{mirjalili2026arro}
Reihaneh Mirjalili, Tobias J{\"u}lg, Florian Walter, and Wolfram Burgard. 2026.
\newblock \href {https://doi.org/10.1109/LRA.2026.3665444} {Augmented reality for {RO}bots ({ARRO}): Pointing visuomotor policies towards visual robustness}.
\newblock \emph{IEEE Robotics and Automation Letters}, 11(4):4785--4792.

\bibitem[{Park et~al.(2024)Park, Lee, Lim, Kim, Park, Heo, Chang, and Choo}]{park2024translation}
ChaeHun Park, Koanho Lee, Hyesu Lim, Jaeseok Kim, Junmo Park, Yu-Jung Heo, Du-Seong Chang, and Jaegul Choo. 2024.
\newblock \href {https://doi.org/10.18653/v1/2024.findings-acl.308} {Translation deserves better: Analyzing translation artifacts in cross-lingual visual question answering}.
\newblock In \emph{Findings of the Association for Computational Linguistics: {ACL} 2024}, pages 5193--5221, Bangkok, Thailand. Association for Computational Linguistics.

\bibitem[{{Physical Intelligence} et~al.(2025){Physical Intelligence}, Black, Brown, Darpinian, Dhabalia, Driess, Esmail, Equi, Finn, Fusai, Galliker, Ghosh, Groom, Hausman, Ichter, Jakubczak, Jones, Ke, LeBlanc, Levine, Li-Bell, Mothukuri, Nair, Pertsch, Ren, Shi, Smith, Springenberg, Stachowicz, Tanner, Vuong, Walke, Walling, Wang, Yu, and Zhilinsky}]{pi2025pi05}
{Physical Intelligence}, Kevin Black, Noah Brown, James Darpinian, Karan Dhabalia, Danny Driess, Adnan Esmail, Michael Equi, Chelsea Finn, Niccolo Fusai, Manuel~Y. Galliker, Dibya Ghosh, Lachy Groom, Karol Hausman, Brian Ichter, Szymon Jakubczak, Tim Jones, Liyiming Ke, Devin LeBlanc, and 17 others. 2025.
\newblock $\pi_{0.5}$: a vision-language-action model with open-world generalization.
\newblock In \emph{Conference on Robot Learning (CoRL)}.

\bibitem[{Qu et~al.(2025)Qu, Song, Chen, Yao, Ye, Ding, Wang, Gu, Zhao, Wang, and Li}]{qu2025spatialvla}
Delin Qu, Haoming Song, Qizhi Chen, Yuanqi Yao, Xinyi Ye, Yan Ding, Zhigang Wang, JiaYuan Gu, Bin Zhao, Dong Wang, and Xuelong Li. 2025.
\newblock {SpatialVLA}: Exploring spatial representations for visual-language-action model.
\newblock In \emph{Robotics: Science and Systems (RSS)}.

\bibitem[{Ren et~al.(2026)Ren, Zhou, Zhou, and Yang}]{ren2026disc}
Hanxiang Ren, Pei Zhou, Xunzhe Zhou, and Yanchao Yang. 2026.
\newblock {DISC}: Decoupling instruction from state-conditioned control via policy generation.
\newblock In \emph{Robotics: Science and Systems (RSS)}.

\bibitem[{Shi et~al.(2025)Shi, Ichter, Equi, Ke, Pertsch, Vuong, Tanner, Walling, Wang, Fusai, Li-Bell, Driess, Groom, Levine, and Finn}]{shi2025hirobot}
Lucy~Xiaoyang Shi, Brian Ichter, Michael Equi, Liyiming Ke, Karl Pertsch, Quan Vuong, James Tanner, Anna Walling, Haohuan Wang, Niccolo Fusai, Adrian Li-Bell, Danny Driess, Lachy Groom, Sergey Levine, and Chelsea Finn. 2025.
\newblock \href {https://arxiv.org/abs/2502.19417} {Hi robot: Open-ended instruction following with hierarchical vision-language-action models}.
\newblock In \emph{International Conference on Machine Learning (ICML)}.

\bibitem[{Shridhar et~al.(2022)Shridhar, Manuelli, and Fox}]{shridhar2021cliport}
Mohit Shridhar, Lucas Manuelli, and Dieter Fox. 2022.
\newblock {CLIPort}: What and where pathways for robotic manipulation.
\newblock In \emph{Proceedings of the 5th Conference on Robot Learning}, volume 164 of \emph{Proceedings of Machine Learning Research}, pages 894--906. PMLR.

\bibitem[{Shridhar et~al.(2023)Shridhar, Manuelli, and Fox}]{shridhar2022peract}
Mohit Shridhar, Lucas Manuelli, and Dieter Fox. 2023.
\newblock Perceiver-actor: A multi-task transformer for robotic manipulation.
\newblock In \emph{Proceedings of The 6th Conference on Robot Learning}, volume 205 of \emph{Proceedings of Machine Learning Research}, pages 785--799. PMLR.

\bibitem[{Singh et~al.(2025)Singh, Shrivastava, Vatsa, Singh, and Bharati}]{singh2025conclip}
Jaisidh Singh, Ishaan Shrivastava, Mayank Vatsa, Richa Singh, and Aparna Bharati. 2025.
\newblock Learn ``no'' to say ``yes'' better: Improving vision-language models via negations.
\newblock In \emph{Proceedings of the IEEE/CVF Winter Conference on Applications of Computer Vision (WACV)}, pages 7991--8001.
\newblock ArXiv:2403.20312.

\bibitem[{Stone et~al.(2023)Stone, Xiao, Lu, Gopalakrishnan, Lee, Vuong, Wohlhart, Kirmani, Zitkovich, Xia, Finn, and Hausman}]{stone2023moo}
Austin Stone, Ted Xiao, Yao Lu, Keerthana Gopalakrishnan, Kuang-Huei Lee, Quan Vuong, Paul Wohlhart, Sean Kirmani, Brianna Zitkovich, Fei Xia, Chelsea Finn, and Karol Hausman. 2023.
\newblock Open-world object manipulation using pre-trained vision-language models.
\newblock In \emph{Proceedings of The 7th Conference on Robot Learning}, volume 229 of \emph{Proceedings of Machine Learning Research}, pages 3397--3417. PMLR.

\bibitem[{Sundaresan et~al.(2023)Sundaresan, Belkhale, Sadigh, and Bohg}]{sundaresan2023kite}
Priya Sundaresan, Suneel Belkhale, Dorsa Sadigh, and Jeannette Bohg. 2023.
\newblock {KITE}: Keypoint-conditioned policies for semantic manipulation.
\newblock \emph{arXiv preprint arXiv:2306.16605}.

\bibitem[{Tang et~al.(2025)Tang, Rajkumar, Zhou, Walke, Levine, and Fang}]{tang2025kalie}
Grace Tang, Swetha Rajkumar, Yifei Zhou, Homer~Rich Walke, Sergey Levine, and Kuan Fang. 2025.
\newblock {KALIE}: Fine-tuning vision-language models for open-world manipulation without robot data.
\newblock In \emph{IEEE International Conference on Robotics and Automation (ICRA)}.

\bibitem[{Thrush et~al.(2022)Thrush, Jiang, Bartolo, Singh, Williams, Kiela, and Ross}]{thrush2022winoground}
Tristan Thrush, Ryan Jiang, Max Bartolo, Amanpreet Singh, Adina Williams, Douwe Kiela, and Candace Ross. 2022.
\newblock \href {https://doi.org/10.1109/CVPR52688.2022.00517} {Winoground: Probing vision and language models for visio-linguistic compositionality}.
\newblock In \emph{Proceedings of the IEEE/CVF Conference on Computer Vision and Pattern Recognition (CVPR)}, pages 5238--5248.

\bibitem[{Truong et~al.(2023)Truong, Baldwin, Verspoor, and Cohn}]{truong2023naysayers}
Thinh~Hung Truong, Timothy Baldwin, Karin Verspoor, and Trevor Cohn. 2023.
\newblock \href {https://doi.org/10.18653/v1/2023.starsem-1.10} {Language models are not naysayers: an analysis of language models on negation benchmarks}.
\newblock In \emph{Proceedings of the 12th Joint Conference on Lexical and Computational Semantics (*SEM 2023)}, pages 101--114, Toronto, Canada. Association for Computational Linguistics.

\bibitem[{Tsai et~al.(2026)Tsai, Jhang, Tai, Lai, Wong, Hsu, Chen, and Sun}]{tsai2026point3d}
Shiang-Feng Tsai, Jin-Cheng Jhang, Yen-Ling Tai, Jia-Hong Lai, Shih-Yun Wong, Kang-Tung Hsu, Yi-Ting Chen, and Min Sun. 2026.
\newblock \href {https://arxiv.org/abs/2606.27663} {Direct action-head injection of a grounded 3d point unlocks spatial and task generalization}.
\newblock In \emph{Conference on Robot Learning (CoRL)}.

\bibitem[{Wang et~al.(2026)Wang, Chen, Liu, Ye, Chen, Lu, Liu, Yu, and Jia}]{wang2026vpvla}
Zixuan Wang, Yuxin Chen, Yuqi Liu, Jinhui Ye, Pengguang Chen, Changsheng Lu, Shu Liu, Bei Yu, and Jiaya Jia. 2026.
\newblock {VP-VLA}: Visual prompting as an interface for vision-language-action models.
\newblock \emph{arXiv preprint arXiv:2603.22003}.

\bibitem[{Wu et~al.(2021)Wu, Kreiss, Ong, and Potts}]{wu2021reascan}
Zhengxuan Wu, Elisa Kreiss, Desmond Ong, and Christopher Potts. 2021.
\newblock {ReaSCAN}: Compositional reasoning in language grounding.
\newblock In \emph{Proceedings of the Neural Information Processing Systems Track on Datasets and Benchmarks}.
\newblock ArXiv:2109.08994.

\bibitem[{Yang et~al.(2026)Yang, Na, Cho, and Yoon}]{yang2026craft}
Taegeun Yang, Youngju Na, Yoonki Cho, and Sung-Eui Yoon. 2026.
\newblock Same scene, different task: Skill alignment for compositional generalization in {VLAs}.
\newblock \emph{arXiv preprint arXiv:2610.00524}.

\bibitem[{Yu et~al.(2025)Yu, Zhao, Liu, Li, Ma, Zhang, Hu, Chen, Xie, Guo, Zhao, and Gao}]{yu2025pointvla}
Hang Yu, Juntu Zhao, Yufeng Liu, Kaiyu Li, Cheng Ma, Di~Zhang, Yingdong Hu, Guang Chen, Junyuan Xie, Junliang Guo, Junqiao Zhao, and Yang Gao. 2025.
\newblock Point what you mean: Visually grounded instruction policy.
\newblock \emph{arXiv preprint arXiv:2512.18933}.

\bibitem[{Yuan et~al.(2024)Yuan, Duan, Blukis, Pumacay, Krishna, Murali, Mousavian, and Fox}]{robopoint2024}
Wentao Yuan, Jiafei Duan, Valts Blukis, Wilbert Pumacay, Ranjay Krishna, Adithyavairavan Murali, Arsalan Mousavian, and Dieter Fox. 2024.
\newblock \href {https://arxiv.org/abs/2406.10721} {{RoboPoint}: A vision-language model for spatial affordance prediction for robotics}.
\newblock In \emph{Conference on Robot Learning (CoRL)}.

\bibitem[{Yuan et~al.(2026)Yuan, Cui, Huang, Chen, Ni, Dong, Li, Zheng, Tang, and Hao}]{yuan2025embodiedr1}
Yifu Yuan, Haiqin Cui, Yaoting Huang, Yibin Chen, Fei Ni, Zibin Dong, Pengyi Li, Yan Zheng, Hongyao Tang, and Jianye Hao. 2026.
\newblock {Embodied-R1}: Reinforced embodied reasoning for general robotic manipulation.
\newblock In \emph{International Conference on Learning Representations}.

\bibitem[{Zawalski et~al.(2024)Zawalski, Chen, Pertsch, Mees, Finn, and Levine}]{zawalski2024ecot}
Micha{\l} Zawalski, William Chen, Karl Pertsch, Oier Mees, Chelsea Finn, and Sergey Levine. 2024.
\newblock \href {https://arxiv.org/abs/2407.08693} {Robotic control via embodied chain-of-thought reasoning}.
\newblock In \emph{Proceedings of the 8th Conference on Robot Learning (CoRL)}, volume 270 of \emph{PMLR}, pages 3157--3181.

\bibitem[{Zhang et~al.(2026{\natexlab{a}})Zhang, Huang, Shailesh, Peng, Duan, and Krishna}]{zhang2026gam}
Gehao Zhang, Weikai Huang, Shailesh Shailesh, Yiyan Peng, Jiafei Duan, and Ranjay Krishna. 2026{\natexlab{a}}.
\newblock Grounded action model: 3d grounding as a foundation for robotics.
\newblock \emph{arXiv preprint arXiv:2609.23863}.

\bibitem[{Zhang and Bisk(2026)}]{zhang2026flatness}
Haochen Zhang and Yonatan Bisk. 2026.
\newblock Flatness preserves instruction following in vision-language-action models.
\newblock \emph{arXiv preprint arXiv:2606.23641}.

\bibitem[{Zhang et~al.(2025{\natexlab{a}})Zhang, Memmel, Kim, Fox, Thomason, Ramos, B{\i}y{\i}k, Gupta, and Li}]{zhang2025peek}
Jesse Zhang, Marius Memmel, Kevin Kim, Dieter Fox, Jesse Thomason, Fabio Ramos, Erdem B{\i}y{\i}k, Abhishek Gupta, and Anqi Li. 2025{\natexlab{a}}.
\newblock {PEEK}: Guiding and minimal image representations for zero-shot generalization of robot manipulation policies.
\newblock \emph{arXiv preprint arXiv:2509.18282}.

\bibitem[{Zhang et~al.(2026{\natexlab{b}})Zhang, Zhu, Zhou, and Chen}]{zhang2026icbench}
Ninghao Zhang, Bin Zhu, Shijie Zhou, and Jingjing Chen. 2026{\natexlab{b}}.
\newblock Restoring linguistic grounding in {VLA} models via train-free attention recalibration.
\newblock \emph{arXiv preprint arXiv:2603.06001}.

\bibitem[{Zhang et~al.(2026{\natexlab{c}})Zhang, Li, Yang, Song, Tian, and Zhang}]{zhang2026seeing}
Qing Zhang, Xuesong Li, Zhaoyuan Yang, Changlin Song, Xinyu Tian, and Jing Zhang. 2026{\natexlab{c}}.
\newblock Seeing is not reaching: Instruction shortcuts override visual grounding in vision-language-action models.
\newblock \emph{arXiv preprint arXiv:2611.32206}.

\bibitem[{Zhang et~al.(2025{\natexlab{b}})Zhang, Xu, Liu, Yu, Li, Gao, Fei, Yin, Wu, Jiang, and Qiu}]{vlabench2025}
Shiduo Zhang, Zhe Xu, Peiju Liu, Xiaopeng Yu, Yuan Li, Qinghui Gao, Zhaoye Fei, Zhangyue Yin, Zuxuan Wu, Yu-Gang Jiang, and Xipeng Qiu. 2025{\natexlab{b}}.
\newblock \href {https://arxiv.org/abs/2412.18194} {{VLABench}: A large-scale benchmark for language-conditioned robotics manipulation with long-horizon reasoning tasks}.
\newblock In \emph{Proceedings of the IEEE/CVF International Conference on Computer Vision (ICCV)}.

\bibitem[{Zhang et~al.(2025{\natexlab{c}})Zhang, Su, Liu, and Yeung-Levy}]{zhang2025negvqa}
Yuhui Zhang, Yuchang Su, Yiming Liu, and Serena Yeung-Levy. 2025{\natexlab{c}}.
\newblock \href {https://arxiv.org/abs/2505.22946} {{NegVQA}: Can vision language models understand negation?}
\newblock In \emph{Findings of the Association for Computational Linguistics: ACL 2025}.

\bibitem[{Zhao et~al.(2026)Zhao, Li, Huang, Ma, Jiang, Jin, Wang, Du, Lin, Ding, Xie, Jiang, Yu, Zhang, Huang, Liu, Lin, and Su}]{zhao2026instructmove}
Mengao Zhao, Ziang Li, Chaodong Huang, Mengchen Ma, Haoyi Jiang, Yiwei Jin, Xinjie Wang, Yun Du, Xuewu Lin, Taojun Ding, Hongyu Xie, Jackson Jiang, Chunlei Yu, Kaihua Zhang, Lichao Huang, Liu Liu, Tianwei Lin, and Zhizhong Su. 2026.
\newblock {InstructMove}: A text-indispensable benchmark for instruction-following manipulation.
\newblock \emph{arXiv preprint arXiv:2608.22990}.

\bibitem[{Zheng et~al.(2026)Zheng, Li, Wang, Liu, Kang, Feng, Zheng, Zou, Chen, Zeng, Zhang, Pang, Liu, Wang, and Zhan}]{xvla2025}
Jinliang Zheng, Jianxiong Li, Zhihao Wang, Dongxiu Liu, Xirui Kang, Yuchun Feng, Yinan Zheng, Jiayin Zou, Yilun Chen, Jia Zeng, Ya-Qin Zhang, Jiangmiao Pang, Jingjing Liu, Tai Wang, and Xianyuan Zhan. 2026.
\newblock \href {https://arxiv.org/abs/2510.10274} {{X-VLA}: Soft-prompted transformer as scalable cross-embodiment vision-language-action model}.
\newblock In \emph{International Conference on Learning Representations (ICLR)}.

\bibitem[{Zheng et~al.(2025)Zheng, Liang, Huang, Gao, Daum{\'e}~III, Kolobov, Huang, and Yang}]{tracevla2024}
Ruijie Zheng, Yongyuan Liang, Shuaiyi Huang, Jianfeng Gao, Hal Daum{\'e}~III, Andrey Kolobov, Furong Huang, and Jianwei Yang. 2025.
\newblock \href {https://arxiv.org/abs/2412.10345} {{TraceVLA}: Visual trace prompting enhances spatial-temporal awareness for generalist robotic policies}.
\newblock In \emph{International Conference on Learning Representations (ICLR)}.

\bibitem[{Zhou et~al.(2025{\natexlab{a}})Zhou, An, Chi, Han, Rong, Zhang, Wang, Wang, Huang, Sheng, and Zhang}]{zhou2025roborefer}
Enshen Zhou, Jingkun An, Cheng Chi, Yi~Han, Shanyu Rong, Chi Zhang, Pengwei Wang, Zhongyuan Wang, Tiejun Huang, Lu~Sheng, and Shanghang Zhang. 2025{\natexlab{a}}.
\newblock \href {https://arxiv.org/abs/2506.04308} {Roborefer: Towards spatial referring with reasoning in vision-language models for robotics}.
\newblock In \emph{Advances in Neural Information Processing Systems (NeurIPS)}.

\bibitem[{Zhou et~al.(2025{\natexlab{b}})Zhou, Xu, Tie, Chen, Zhang, Chu, Zhou, and Sun}]{liberopro2025}
Xueyang Zhou, Yangming Xu, Guiyao Tie, Yongchao Chen, Guowen Zhang, Duanfeng Chu, Pan Zhou, and Lichao Sun. 2025{\natexlab{b}}.
\newblock {LIBERO-PRO}: Towards robust and fair evaluation of vision-language-action models beyond memorization.
\newblock \emph{arXiv preprint arXiv:2510.03827}.

\bibitem[{Zhu et~al.(2022)Zhu, Joshi, Stone, and Zhu}]{zhu2022viola}
Yifeng Zhu, Abhishek Joshi, Peter Stone, and Yuke Zhu. 2022.
\newblock {VIOLA}: Imitation learning for vision-based manipulation with object proposal priors.
\newblock In \emph{Proceedings of the 6th Conference on Robot Learning (CoRL)}.

\end{thebibliography}

\appendix
\section{Evaluation Sets and Splits}
\label{app:sets}

This appendix gives the size, split and construction of the evaluation sets of Section~\ref{sec:diagnosis} (Table~\ref{tab:sets}). The three-bowl set is described with its results in Appendix~\ref{app:h1}.

\begin{table*}[t]
  \centering\small
  \setlength{\tabcolsep}{5pt}
  \begin{tabular}{llrrrcc}
    \toprule
    & & & \multicolumn{2}{c}{Episodes} & \multicolumn{2}{c}{Initial states} \\
    \cmidrule(lr){4-5}\cmidrule(lr){6-7}
    Set & Change & Tasks & Val. & Test & Validation & Test \\
    \midrule
    CF-Spatial & target & 15 & 750 & 150 & 0--39, new 60--69 & new 70--79 \\
    CF-Object & target & 10 & 400 & 150 & 0--39 & new \\
    PRO-spatial$^\dagger$ & scene, goal & 10 & 800 & 200 & 0--39 & 40--49 \\
    Negation, first set$^\dagger$ & target & 9 & \multirow{3}{*}{40} & 108 & \multirow{3}{*}{one LIBERO-PRO task} & new \\
    Negation, second set$^\dagger$ & target & 9 & & 108 & & new \\
    Negation, third set & target & 9 & & 108 & & new \\
    Paired negation ($^\dagger$\pizf{}) & target & 9 & -- & 360 & -- & new \\
    Three bowls & target & 9 & -- & 360 & -- & new \\
    VLABench-CF ($^\dagger$\pizf{}) & target & 15 & 600 & 300 & new $k$=0--39 & new $k$=80--99 \\
    \bottomrule
  \end{tabular}
  \caption{Evaluation sets. Episodes per policy and seed. Change: what differs from the training instruction of the layout. States 0--49 are the official initial states of each task, and new states are drawn by us. PRO-spatial: the moved plate (scene) and the changed goal of LIBERO-PRO. $^\dagger$Also run during development (Appendix~\ref{app:testuse}).}
  \label{tab:sets}
\end{table*}

\paragraph{Validation and test.}
\label{app:testuse}
Design choices were made on the validation states. Every CF-Spatial validation result in the paper uses states 0--39, which gives 600 episodes for the 15 tasks and 200 for the bowl tasks alone, fewer where stated. In Figure~\ref{fig:teaser}b the released X-VLA checkpoint ran 30 episodes with the original instructions. States 60--69 only compared policy variants during development. Four test sets were also run during development and carry $\dagger$, namely PRO-spatial, the first and second negation sets and, for \pizf{}, the paired negation set, whose negated instructions informed its close-up. On the second negation set one of three training seeds of the pointer failed on several instructions, which led us to reword the negated training expressions (Appendix~\ref{app:training}). The third set was drawn after that and is the negation set of Table~\ref{tab:main}. For \pizf{} on VLABench-CF, the variant with the close-up was tested first and the variant with the second camera, chosen on validation states, second (Appendix~\ref{app:vlb}); these cells also carry $\dagger$. Earlier versions of the method also ran on states that no reported result uses. An X-VLA version on CF-Spatial states 40--49 and a \pizf{} version on states 50--59 met the criteria set for them. On CF-Object states 40--49 a new X-VLA version succeeded more often than the previous one but placed wrong objects in 9.7\% of episodes against none, above the margin of two points set beforehand, and was not confirmed. Earlier versions also ran on VLABench-CF states 40--59. Every other test set was drawn after development, checked against earlier states as described below and run once per policy with fixed code and checkpoints, apart from the VLABench episodes stopped by a simulator error (see VLABench-CF below) and the second run of the three-bowl test (Appendix~\ref{app:h1}).

\paragraph{CF-Spatial.}
We use the fifteen LIBERO-CF spatial tasks with the official instructions. Five ask for a black bowl by relation: on the cookie box, next to the ramekin, next to the plate, and on the wooden cabinet (two layouts). Ten ask to place the cookie box or the ramekin on the plate. An episode lasts at most 220 steps after 10 waiting steps. The referent of each relational bowl task is computed from the initial object positions.

\paragraph{New initial states.}
New LIBERO states were drawn with the official LIBERO-CF sampler under fixed seeds. A candidate state was kept if objects moved by at most 2\,cm horizontally during 10 no-op steps, no goal condition held after waiting, and its layout differed by more than 5\,mm from every official initial state, from every first frame of the training data and from every state drawn before it. The first ten accepted states per task form a set of new CF-Spatial states, and the new CF-Object states, fifteen per task, follow the same rules.

\paragraph{Negation.}
Each of the nine tasks takes a LIBERO-Spatial layout with two black bowls and asks to ``pick the akita black bowl not \textit{R} and place it on the plate'', the phrasing of the LIBERO-PRO negation task, where \textit{R} is the official relation of the other bowl in that layout: between the plate and the ramekin, in the top layer of the wooden cabinet, next to the cookies box, next to the plate, next to the ramekin, on the cookies box, on the ramekin, on the stove, or on the wooden cabinet. All three test sets contain the LIBERO-PRO task used for validation and eight new ones. Initial states were sampled with seeds derived from a hash of the task and index. After 10 no-op steps a state was kept if every object still stood upright, the instructed bowl was visible, and the relation held for the excluded bowl and failed for the instructed one with a margin. For the first set 108 of 115 candidates met these rules. The second and the third set of 108 states over the same tasks were drawn with new seeds and kept more than 5\,mm from every state of the earlier sets.

\paragraph{Paired negation.}
The paired set adds to each negation task a second relation $R'$, which the other bowl satisfies and the bowl of the official relation $R$ violates. States are drawn under fresh seeds with the sampler and acceptance rules of the negation set, and each layout differs by at least 1\,cm from every official initial state of the task and every state of the first negation set. Candidate relations come from the vocabulary of the negation pointer's training data and are checked with the margins of the test set. For each task the generator accepts up to 40 states, takes as $R'$ the candidate that holds in most of them, and keeps the first ten states in which it holds. Each of the 90 states is evaluated under four instructions, ``pick up the black bowl [not] $R$ and place it on the plate'' with $R$ or $R'$, and the goal is the bowl the instruction denotes. The affirmative $R$ instruction is the official training instruction of the task.

\paragraph{VLABench-CF.}
The set uses five pick-and-place primitives (select fruit, select toy, add condiment, insert flower, select drink) and three kinds of instruction. For a rarely requested object, the scene holds the object most often targeted in training together with a rarely or never targeted one, and the instruction names the latter. For a relational instruction, two instances of one object stand side by side, with the container between them except in add condiment and select drink, and the instruction names one by its side. Negation instructions name the target as ``the \textit{category} that is not the \textit{X}'' in the action phrase of their task, for example ``Put \ldots{} into the \textit{container}''. Validation and test states were drawn with seeds from a hash of instruction kind, task and state index, and test states were deduplicated against all states drawn before them. Episodes run for at most 400 policy steps. An episode in which the simulator reports an invalid physics state ends there and counts as a failure (40 of 4800 test episodes). A test episode that stopped on such an error before its outcome was recorded was run a second time, and the second run counts whatever its outcome. The first stable grasp is the first step at which one object is held for three consecutive policy steps. In the released VLABench a container with a door reports itself as grasped at every step, so we leave such containers out of the grasp check. On VLABench the pointer is queried once, at the first policy step, and both policies keep its points for the whole episode. For add condiment and select drink the policies use only the pick point, and X-VLA returns to actions in the robot frame once the gripper closes. The discs of \pizf{} have radii of 30, 35 and 43 pixels there. Pointer labels on VLABench frames are the mask pixel farthest from the mask boundary.

\paragraph{Leakage.}
No CF-Spatial (scene, referent, instruction) triple and no initial state 40--49 of any suite appears in pointer or policy supervision, and an exact-match check finds no overlap between the training data and the test states. CF-Spatial instructions can occur as strings in pointer training, on re-arranged layouts. The negation test instructions are new strings, but eight of the nine follow the template of the negated training expressions, ``the black bowl not $R$ the $A$'', and their relations also occur there with the same landmark. The ninth, ``between the plate and the ramekin'', was held out from negated pointer training, which does contain ``between'' with other landmarks. On it X-VLA succeeds in 73.1\% and \pizf{} in 60.2\% of the third-set episodes, averaged over the three pointer seeds. Generated pointer layouts are discarded when every object of a validation state lies within 5\,cm of a generated object.

\section{Training and Inference}
\label{app:training}

This appendix gives the training recipes of the pointer (Section~\ref{sec:method}) and of the policies and baselines (Section~\ref{sec:setup}), and the cost of querying the pointer. All runs use one A800 80GB GPU.

\paragraph{Pointer.}
The pointer is Qwen3-VL-4B-Instruct with all 4.4B parameters trained. The pick prompt is ``Instruction: \textit{instruction}'' followed on a new line by ``Output the point (x, y) on the object to pick up, in 0-1000 normalized image coordinates.'', and the place prompt asks in the same format for the point where the picked object must be placed. Labels are the centroids of the simulator masks of the referent and of the destination in the 256-pixel front view, moved to the nearest mask pixel when they fall outside the mask. Table~\ref{tab:pointers} gives the training mixtures and the pointer behind each result. Every pointer starts from Qwen3-VL-4B and is fully fine-tuned on the base mixture plus its added data, except that the VLABench pointer continues training from the negation pointer. The re-arranged layouts come from LIBERO-Spatial and LIBERO-90, and in them the relational referent is on one side of the other bowl in 55\% of the pick queries and on the other side in 45\%. An expression ``the black bowl not $R$ the $A$'' is generated only if every other bowl satisfies $R$ and the referent violates it, with a 3\,cm margin on each side for direction words and ``between''. For the negation pointer, 70\% of the negated queries are then reworded with other phrases for the negation, the relation, the landmark and the bowl, which becomes ``akita black bowl'', ``dark bowl'' or ``black ceramic bowl''. The first is the LIBERO object name used by the test instructions, and no complete test instruction occurs in the training text. The multilingual, three-bowl and VLABench pointers use the expressions before this rewording. Training takes about 4.8 hours. On LIBERO the pointer is queried before every action chunk, on VLABench once.

\begin{table}[t]
  \centering\footnotesize
  \setlength{\tabcolsep}{3pt}
  \begin{tabular}{p{0.8\columnwidth}r}
    \toprule
    Training data of the base pointer & \% \\
    \midrule
    Re-arranged layouts, pick labels & 38 \\
    Re-arranged layouts, place labels & 7 \\
    Frames of the scripted demonstrations & 5 \\
    LIBERO-Spatial training frames & 13 \\
    LIBERO-90 training frames & 8 \\
    Generated relational and naming queries & 10 \\
    Place labels on official frames & 4 \\
    LIBERO-Object and LIBERO-90 frames, target of the demonstration & 15 \\
    \midrule
    \multicolumn{2}{l}{\textit{Training data of the negation pointer}} \\
    Base mixture & 82 \\
    Negated pick expressions & 12 \\
    Their positive counterparts on the same frame & 4 \\
    Place labels on negation frames & 2 \\
    \bottomrule
  \end{tabular}

  \vspace{4pt}
  \begin{tabular}{lp{0.21\columnwidth}rp{0.24\columnwidth}}
    \toprule
    Pointer & Added data & Queries & Used for \\
    \midrule
    Base & -- & 83,211 & CF-Spatial, CF-Object, PRO-spatial \\
    Negation & negations & 100,081 & negation sets \\
    Multilingual & negations, translations & 572,157 & Table~\ref{tab:lang} \\
    Three-bowl & negations, three bowls & 114,766 & Table~\ref{tab:h1} \\
    VLABench & negations, VLABench & 114,283 & VLABench \\
    \bottomrule
  \end{tabular}
  \caption{Pointer training. Top: share of training samples. Bottom: the pointer behind each result, the data it adds to the base mixture, and all labelled queries it is trained on. The three-bowl pointer leaves out the queries with a held-out relation and landmark pair.}
  \label{tab:pointers}
\end{table}

\paragraph{X-VLA.}
We fine-tune all 0.9B parameters of the released X-VLA LIBERO checkpoint. Batches mix LIBERO-Spatial demonstrations, LIBERO-Object, a LIBERO-90 subset and LIBERO-90 scenes with relational bowls, with relative sampling weights 0.32, 0.24, 0.15 and 0.12. During training the pointer input is the cached prediction of the trained pointer on each frame. A frame without a valid prediction takes the latest earlier one of its episode. If there is none, a place point is replaced by the predicted pick point and a pick point by the simulator's. With probability 0.5 the approach segment is warped by up to 12\,cm, and the wrist view is greyed where the warp moves the gripper by at least 2\,cm, which the baseline does not do. The action head also receives two tokens, one encoding the fixed image centre where the point lies and one pooled from the visual features at the point, which add 3.69M parameters. No absolute image coordinate of the point reaches the head. Training takes about three hours.

\paragraph{\pizf{}.}
We fine-tune all 3.35B parameters of the released \pizf{} LIBERO checkpoint, converted to PyTorch. The 300 scripted demonstrations pick up objects other than the cookie box and the ramekin in randomised layouts and place them on the plate, and only episodes that end with the object on the plate are kept. In the masked view the three discs have radii of 28 (pick), 32 (place) and 40 (gripper) pixels in the 256-pixel view, with 2-pixel rings, magenta for pick and cyan for place. The close-up is cut from the same front render, 64 pixels wide around the current point, grey beyond 28 (pick) or 32 (place) pixels, and resized to 224 pixels. The pointer is queried every five environment steps, before each action chunk. During training a frame without a valid cached prediction takes the latest earlier prediction of its episode, or the next later one if there is none, while at test the pointer sees only the current frame. Training takes 11 to 13 hours.

\paragraph{Matched-data baselines.}
The scripted controller generates robot demonstrations in the re-arranged layouts and the two-bowl negation scenes of pointer training, with their instructions, the negated ones before rewording, and keeps the 2,970 that end with the object on the plate (1,605 layouts, 1,365 negation scenes). Each baseline then trains with these demonstrations at the share of training samples the negation pointer gives the same scenes, 54.9\%, and otherwise with its unchanged recipe and seeds. These policies read the instruction and see no points. The policy-fix rows of Table~\ref{tab:main} run the fine-tuned baselines with TF-CAG at its published guidance scale of 1.5, or, on the negation set, with each negated instruction rewritten as an affirmative one by Qwen3-VL-8B without fine-tuning. Every rewrite of ``not in the top layer of the wooden cabinet'' names the middle or lower drawer, although the bowl stands on top of the cabinet.

\paragraph{Optimisation.}
All runs use a cosine schedule after warm-up with the hyper-parameters of Table~\ref{tab:hparams}. Policies use AdamW with $\beta=(0.9, 0.95)$ and gradient clipping at 1.0. X-VLA accumulates gradients over two batches of 16 and scales the learning rate of its vision-language part by 0.1, as in its released recipe. The pointer uses a 0.2 learning-rate multiplier on the vision encoder and 512-pixel inputs. On VLABench both policies start from their released VLABench checkpoints and train for 6000 steps, \pizf{} with a peak learning rate of 2.5e-5.

\begin{table}[t]
  \centering\small
  \setlength{\tabcolsep}{3pt}
  \begin{tabular}{lccc}
    \toprule
    & Pointer & X-VLA & \pizf{} \\
    \midrule
    Initialisation & Qwen3-VL & LIBERO & LIBERO \\
    Trained params & 4.4B & 0.9B & 3.35B \\
    Steps & 3000 & 3000 & 3000 \\
    Batch & 32 & 32 & 32 \\
    Learning rate & 1e-5 & 1e-4 & 5e-5 \\
    Warm-up steps & 100 & 300 & 300 \\
    Final LR factor & 0 & 0.1 & 0.1 \\
    Precision & bf16$^\ast$ & bf16$^\ast$ & bf16 \\
    Peak memory & 61\,GiB & 20\,GiB & 29\,GiB \\
    \bottomrule
  \end{tabular}
  \caption{Training hyper-parameters. Final LR factor: the final learning rate relative to the peak. Peak memory is what PyTorch allocates. $^\ast$With fp32 master weights.}
  \label{tab:hparams}
\end{table}

\paragraph{Inference cost.}
On A800 GPUs shared with other jobs, a pointer query took a median of 1.3\,s for X-VLA, which asks about six times per episode, and 2.4\,s for \pizf{}, which asks before every action chunk, in the CF-Spatial validation runs of Table~\ref{tab:ablate}. Pointer time is then 72\% of the wall-clock time of a \pizf{} episode, and the \pizf{} loop runs at 1.4 environment steps per second. Querying the pointer only before the first action chunk and before the first chunk after the gripper closes, and reusing the two points in between, raises this to 4.4 steps per second with two queries per episode. Table~\ref{tab:cost} gives the resulting change in success.

\begin{table}[t]
  \centering\small
  \setlength{\tabcolsep}{4pt}
  \begin{tabular}{lrc}
    \toprule
    States & $\Delta$ & 95\% interval \\
    \midrule
    CF-Spatial, validation & $+0.4$ & $-2.1$ to $+2.9$ \\
    CF-Spatial, test & $-3.8$ & $-8.7$ to $+1.1$ \\
    CF-Object, test & $+1.3$ & $-4.2$ to $+6.9$ \\
    Negation, second set$^\dagger$ & $-6.2$ & $-10.8$ to $-1.5$ \\
    \bottomrule
  \end{tabular}
  \caption{Success of \pizf{} with \method{} when the pointer is queried twice per episode, minus querying before every action chunk (points), three seeds. Validation: the states and instructions of Table~\ref{tab:ablate}. Test: those of Table~\ref{tab:main}, and for negation the second set with the pointer before its negated expressions were reworded.}
  \label{tab:cost}
\end{table}

\section{Intervals and Pointer Updates}
\label{app:dev}

This appendix gives the intervals, per-kind results and pointer analyses behind Sections~\ref{sec:cf-results} and~\ref{sec:pointer-edits}.

\paragraph{Intervals.}
Differences are computed from episode counts and rounded last, so they can deviate by 0.1 from the difference of two printed rates. Every gain in Table~\ref{tab:ci} holds for each policy seed and under bootstrap resampling of initial states or of whole tasks, except for \pizf{} on LIBERO-PRO. On the moved plate both of its intervals include zero, and on the changed goal the task interval does. Task success on VLABench changes by $+0.1$ points for X-VLA (95\% state-bootstrap interval $[-2.8, 3.0]$) and by $+4.9$ for \pizf{} ($[1.6, 8.2]$, and $[-1.8, 12.1]$ over tasks). For \pizf{}, successes rise from 49 to 94 of 360 on add condiment and select drink, which use only the pick point, and go from 36 to 35 of 540 on the other three tasks. The gain of \pizf{} in first grasps there comes mostly from seed 0. With the base pointer, 61 of the 64 successes of the two policies on the third negation set come from the task whose excluded bowl is on the wooden cabinet, and the other eight tasks have three in 288 episodes for X-VLA and none for \pizf{}. The task bootstrap resamples the 15 CF-Spatial tasks, the 10 tasks of CF-Object and of each PRO-spatial perturbation, the 9 negation tasks and the 15 pairs of VLABench primitive and instruction kind.

\paragraph{Pointer seeds.}
We trained the base and the negation pointer with two more seeds each and repeated the test runs with the same policy weights, initial states and instructions (Table~\ref{tab:seed}). Both policies stay far above their baselines on all three sets with every pointer. On CF-Spatial every base pointer marks the instructed object in every first frame. On CF-Object the seeds find different items. Neither policy succeeds on tomato sauce with the second or third pointer, or on alphabet soup with the third, while both succeed about three times as often on barbecue sauce with either.

The first training runs of the negation pointer, before the rewording of Appendix~\ref{app:training}, differed widely on the second negation set. Almost all of the second pointer's loss came from ``not in the top layer of the wooden cabinet'', where it marks the excluded bowl in 11 of 12 initial states. The third pointer fails almost completely on four of the nine instructions, those with the cookie box or the wooden cabinet, and often marks the ramekin there. The test instructions call the bowl ``akita black bowl'', its LIBERO object name, and the negation training data only ``black bowl''. On 815 negated validation queries, changing ``black bowl'' to the LIBERO name lowers the accuracy of the third pointer from 99.8\% to 74.2\% and moves that of the other two by about 0.1 points. We therefore reworded the negated training expressions, retrained all three pointers and drew the third test set. There the weakest pointer seed reaches more than 75\% success with both policies, against about 45\% before the rewording, while X-VLA loses 3.4 points with the second seed. The second and third reworded pointers still mark the excluded bowl in all 12 states of ``not in the top layer of the wooden cabinet'' and are right on every other first frame.

\begin{table*}[t]
  \centering\footnotesize
  \begin{tabular}{l cccc cc}
    \toprule
    & \multicolumn{4}{c}{Pointer seed} & \multicolumn{2}{c}{Change from first} \\
    \cmidrule(lr){2-5}\cmidrule(lr){6-7}
    & 1st & 2nd & 3rd & Mean & 2nd & 3rd \\
    \midrule
    \multicolumn{7}{l}{\textit{CF-Spatial, base pointer}} \\
    X-VLA & 52.9 & 54.0 & 52.0 & 53.0 & $[-1.8, 4.2]$ & $[-3.8, 2.0]$ \\
    \pizf{} & 64.4 & 59.6 & 60.2 & 61.4 & $[-10.0, 0.2]$ & $[-9.1, 0.7]$ \\
    Wrong, X-VLA / \pizf{} & 4.2 / 8.2 & 4.2 / 8.7 & 4.4 / 8.4 & 4.3 / 8.4 & & \\
    On target & 100.0 & 100.0 & 100.0 & 100.0 & & \\
    \midrule
    \multicolumn{7}{l}{\textit{CF-Object, base pointer}} \\
    X-VLA & 26.0 & 23.1 & 20.9 & 23.3 & $[-7.8, 2.0]$ & $[-11.6, 1.3]$ \\
    \pizf{} & 39.1 & 33.6 & 35.1 & 35.9 & $[-12.2, 1.1]$ & $[-10.9, 2.9]$ \\
    Wrong, X-VLA / \pizf{} & 9.3 / 25.6 & 11.3 / 24.2 & 3.1 / 16.0 & 7.9 / 21.9 & & \\
    On target & 84.2 & 68.4 & 80.0 & 77.6 & & \\
    \midrule
    \multicolumn{7}{l}{\textit{Negation, third set, negation pointer}} \\
    X-VLA & 91.7 & 79.0 & 78.7 & 83.1 & $[-18.8, -6.5]$ & $[-19.8, -6.8]$ \\
    \pizf{} & 86.1 & 76.9 & 77.8 & 80.2 & $[-14.5, -4.3]$ & $[-13.9, -3.1]$ \\
    On target & 100.0 & 88.9 & 88.9 & 92.6 & & \\
    \midrule
    \multicolumn{7}{l}{\textit{Negation, third set, negation pointer before rewording}} \\
    X-VLA & 91.7 & 82.4 & 45.4 & 73.1 & $[-15.4, -3.4]$ & $[-56.2, -36.4]$ \\
    \pizf{} & 82.4 & 76.2 & 44.8 & 67.8 & $[-11.1, -1.2]$ & $[-46.0, -29.3]$ \\
    On target & 100.0 & 89.8 & 50.9 & 80.2 & & \\
    \midrule
    \multicolumn{7}{l}{\textit{Negation, second set$^\dagger$, negation pointer before rewording}} \\
    X-VLA & 90.7 & 82.1 & 48.1 & 73.7 & $[-14.8, -2.8]$ & $[-52.2, -33.3]$ \\
    \pizf{} & 85.8 & 81.5 & 48.8 & 72.0 & $[-9.0, 0.0]$ & $[-46.3, -28.1]$ \\
    On target & 100.0 & 89.8 & 54.6 & 81.5 & & \\
    \bottomrule
  \end{tabular}
  \caption{Success (\%) with three training seeds of each pointer and the same policies, three policy seeds pooled. Change: 95\% bootstrap intervals over initial states. Wrong: episodes that end with a wrong object on the destination. On target: first pick point on the instructed object. Table~\ref{tab:main} gives the means, and tables that do not say otherwise use the first seed.}
  \label{tab:seed}
\end{table*}

\begin{table*}[t]
  \centering\footnotesize
  \setlength{\tabcolsep}{3.5pt}
  \begin{tabular}{l cccc cccc}
    \toprule
    & \multicolumn{4}{c}{X-VLA} & \multicolumn{4}{c}{\pizf{}} \\
    \cmidrule(lr){2-5}\cmidrule(lr){6-9}
    Test set & $\Delta$ & Seeds 0/1/2 & States & Tasks & $\Delta$ & Seeds 0/1/2 & States & Tasks \\
    \midrule
    \multicolumn{9}{l}{\textit{\method{} $-$ fine-tuned baseline}} \\
    CF-Spatial & 45.9 & 47.6/47.3/42.7 & 39.6--52.0 & 29.6--61.9 & 41.4 & 42.7/34.7/46.9 & 36.1--46.7 & 27.9--55.1 \\
    CF-Object & 23.3 & 28.0/22.7/19.3 & 19.9--26.9 & 12.2--35.4 & 19.3 & 17.6/22.2/18.0 & 13.0--25.2 & 2.9--35.5 \\
    Negation, third set & 82.8 & 87.7/79.3/81.5 & 78.2--87.2 & 66.9--94.3 & 79.9 & 82.1/79.0/78.7 & 74.3--85.2 & 61.6--93.2 \\
    PRO-spatial plate$^\dagger$ & 59.0 & 66.0/56.0/55.0 & 51.0--67.0 & 35.7--80.7 & 2.3 & 4.0/1.0/2.0 & $-$5.3--9.7 & $-$16.3--20.0 \\
    PRO-spatial goal$^\dagger$ & 48.3 & 48.0/47.0/50.0 & 38.7--58.0 & 24.3--70.3 & 25.0 & 28.0/23.0/24.0 & 15.0--35.0 & $-$2.7--53.0 \\
    VLABench, first grasp & 12.1 & 10.0/12.7/13.7 & 8.4--15.9 & 4.8--21.0 & 7.9$^\dagger$ & 16.7/4.7/2.3 & 4.0--11.8 & 0.3--16.7 \\
    \midrule
    \multicolumn{9}{l}{\textit{negation pointer $-$ base pointer}} \\
    Negation, first set$^\dagger$ & 81.5 & 86.1/78.7/79.6 & 75.0--87.3 & 62.3--95.1 & 78.7 & 76.9/77.8/81.5 & 71.3--85.5 & 56.2--96.0 \\
    Negation, third set & 73.6 & 77.5/71.0/72.2 & 66.6--79.9 & 53.4--90.7 & 70.1 & 71.9/69.8/68.5 & 62.7--77.1 & 46.0--90.3 \\
    \bottomrule
  \end{tabular}
  \caption{Success difference (points), pooled and per seed, with 95\% bootstrap intervals over initial states (the seeds of a state resampled together) and over tasks, 10,000 resamples. Seeds: policy seeds. The first three rows and the last average three pointer seeds, which are resampled together with the state or task, and the others use the first. Test sets as in Table~\ref{tab:sets}. Plate, goal: the moved plate or the changed goal. VLABench, first grasp: first stable grasps on the instructed object. $^\dagger$Also run during development.}
  \label{tab:ci}
\end{table*}

\paragraph{Published pointing systems.}
Table~\ref{tab:pointing} reports \pizf{} over all 50 LIBERO-PRO initial states, the protocol of prior work, next to two published pointing systems.

\begin{table}[t]
  \centering\small
  \setlength{\tabcolsep}{5pt}
  \begin{tabular}{l cc}
    \toprule
    Method & Plate & Goal \\
    \midrule
    \pizf{}, fine-tuned & 60.7 & 54.5 \\
    \quad + 3D point$^\ddagger$ & \textbf{69.4} & 81.2 \\
    \quad + \method{} & 63.7 & 79.8 \\
    GAM$^\ddagger$ & 60.0 & \textbf{88.0} \\
    \bottomrule
  \end{tabular}
  \caption{LIBERO-PRO over all 50 official initial states (\%), forty of them our validation states, three seeds pooled. Plate, Goal: the plate moves, or the goal and its instruction change. $^\ddagger$Reported by \citet{tsai2026point3d}, whose points come from the simulator, and by \citet{zhang2026gam} for their Grounded Action Model (GAM), both trained under other setups.}
  \label{tab:pointing}
\end{table}

\paragraph{VLABench.}
\label{app:vlb}
On frames of the five tasks that were not used in training, the pointer places 98.7\% of pick and 100\% of place points within 3 pixels of the target mask. It does worse on mahjong tiles and playing cards, which differ only by the printed symbol. On the test states \method{} gains most on negation, and on relational instructions both policies with \method{} complete fewer tasks than their baselines, although X-VLA grasps the instructed object first more often (Table~\ref{tab:vlb}). In 45 of the 100 relational test states the relation asks for the instance that training demonstrations do not usually pick. There \pizf{} with \method{} first grasps the instructed instance in 11.1\% of episodes against 14.8\% for its baseline, and X-VLA with \method{} does not differ measurably from its baseline. Both policies with \method{} more often end without any stable grasp. After a first stable grasp on the instructed object, X-VLA with \method{} completes the task less often than its baseline and \pizf{} with \method{} about as often. X-VLA with \method{} does so in 102 of 257 counterfactual episodes (39.7\%) and its baseline in 101 of 148 (68.2\%). For \pizf{} the counts are 108 of 242 (44.6\%) and 68 of 171 (39.8\%). With the close-up in place of the second camera, as on LIBERO, \pizf{} with \method{} succeeded 4.8 points less often on counterfactual validation states (seed 0, interval $[1.5, 8.3]$), so the VLABench policy keeps the second camera. On the test states the close-up variant succeeds in 11.1\% of counterfactual episodes and first grasps the instructed object in 34.0\%.

\begin{table*}[t]
  \centering\small
  \setlength{\tabcolsep}{4pt}
  \begin{tabular}{l ccc ccc ccc c cc}
    \toprule
    & \multicolumn{3}{c}{Rare object} & \multicolumn{3}{c}{Relational} & \multicolumn{3}{c}{Negation} & No & \multicolumn{2}{c}{Original} \\
    \cmidrule(lr){2-4}\cmidrule(lr){5-7}\cmidrule(lr){8-10}\cmidrule(lr){12-13}
    Policy & Corr. & Train. & Succ. & Corr. & Train. & Succ. & Corr. & Train. & Succ. & grasp & Corr. & Succ. \\
    \midrule
    X-VLA, fine-tuned & 10.7 & 67.0 & 7.7 & 31.0 & 41.7 & \textbf{20.3} & 7.7 & 90.3 & 6.0 & \textbf{17.3} & 81.7 & \textbf{53.3} \\
    X-VLA + \method{} & \textbf{19.7} & \textbf{45.3} & 6.3 & \textbf{38.3} & 39.0 & 14.0 & \textbf{27.7} & \textbf{34.7} & \textbf{14.0} & 40.1 & 79.7 & 39.3 \\
    \midrule
    \pizf{}, fine-tuned & 18.7 & 45.0 & 6.7 & 33.0 & 49.0 & \textbf{19.0} & 5.3 & 68.3 & 2.7 & \textbf{31.3} & 66.3 & 24.7 \\
    \pizf{} + \method{}$^\dagger$ & 22.0 & \textbf{33.0} & 12.0 & 29.0 & \textbf{34.3} & 11.7 & \textbf{29.7} & \textbf{22.0} & \textbf{19.3} & 46.6 & 61.0 & 20.7 \\
    \bottomrule
  \end{tabular}
  \caption{VLABench test states per kind of instruction (\%), three seeds, 300 episodes per cell and 900 for No grasp, which pools the three counterfactual kinds. Corr., Train.: the first stable grasp is on the instructed object, or on the object that training demonstrations of the scene usually pick (for relational instructions the instance nearer the average training grasp position). Succ.: task success. No grasp: counterfactual episodes without any stable grasp. Original: the original instructions on 100 further states drawn the same way. Bold and $\dagger$ as in Table~\ref{tab:main}.}
  \label{tab:vlb}
\end{table*}

\paragraph{Paired negation.}
On the paired set the baselines answer with the bowl of the training instruction, and both policies with \method{} answer with the bowl the instruction denotes (Table~\ref{tab:e1}). The pointer of \method{} marks the denoted bowl for all 360 instructions, and the base pointer marks the bowl that satisfies the relation for 171 of the 180 negated instructions. Policies that also read the instruction keep the affirmative $R$, the training instruction, and lose much of the negated ones. Under ``not $R$'' \pizf{} with the instruction puts the excluded bowl on the plate in more than a third of its episodes, and X-VLA rarely does.

\begin{table}[t]
  \centering\footnotesize
  \setlength{\tabcolsep}{1.2pt}
  \begin{tabular}{l ccc ccc}
    \toprule
    & \multicolumn{3}{c}{X-VLA} & \multicolumn{3}{c}{\pizf{}$^\dagger$} \\
    \cmidrule(lr){2-4}\cmidrule(lr){5-7}
    Instruction & Base & \method{} & +\,instr. & Base & \method{} & +\,instr. \\
    \midrule
    \multicolumn{7}{l}{\textit{goal: the bowl that satisfies $R$}} \\
    $R$ & \textbf{97.8} & 94.1 & 93.3 & 95.6 & 94.1 & 95.6 \\
    not $R'$ & 57.4 &\textbf{95.9} & 52.6 & 59.6 & \textbf{96.7} & 74.4 \\
    \multicolumn{7}{l}{\textit{goal: the other bowl}} \\
    $R'$ & 33.3 &\textbf{89.3} & 74.1 & 35.2 & \textbf{82.6} & 73.0 \\
    not $R$ & 0.0 &\textbf{91.9} & 36.7 & 0.0 & \textbf{90.0} & 22.2 \\
    \midrule
    Same bowl & 79.3 &\textbf{0.0} & -- & 88.5 & \textbf{8.1} & -- \\
    All four & 0.0 &\textbf{78.9} & -- & 0.0 & \textbf{70.4} & -- \\
    Excluded & 95.6 &\textbf{0.0} & 3.3 & 95.6 & \textbf{5.9} & 37.4 \\
    \bottomrule
  \end{tabular}
  \caption{Paired negation set (\%), three seeds, first pointer seed before rewording, 90 states per instruction and seed. Same bowl: pairs (of 540) with one bowl placed under a relation and under its negation. All four: states and seeds (of 270) with all four instructions right. Excluded: the excluded bowl placed under ``not $R$''. Base: the fine-tuned baseline. +\,instr.: \method{} also reading the instruction. Bold as in Table~\ref{tab:dropout}. $^\dagger$Also run during development.}
  \label{tab:e1}
\end{table}

\paragraph{Three identical bowls.}
\label{app:h1}
The three-bowl test uses the nine layouts of the negation test set with a third black bowl added, every bowl at least 5\,cm from every bowl position of the official initial states of its task. Each state comes with four instructions in two pairs, one affirmative and one negated. The two instructions of a pair use the same relation words with different landmarks and ask for different bowls. Most instructions join two direction words (left of, right of, in front of, behind) with two different landmarks, and the rest use between or next to. Landmarks are the plate, the cookie box, the ramekin, the stove and the wooden cabinet, and left and right are from the robot's side. An affirmative instruction holds for its bowl and fails for each other bowl. A negated one describes the two other bowls, which satisfy both relations, in one of three phrasings that never occur in training (``leave the two black bowls R where they are; pick up the other one'', ``do not touch the two black bowls R; instead pick up the third black bowl'', ``the black bowl that is neither of the two bowls R''). Each relation must hold or fail with a margin, at least 10\,cm on the named side of the landmark for a direction word. In every pair that joins two relations, no rule that picks the bowl nearest to or farthest from the named objects is right on both instructions, and none of 25 shortcut rules, which include the nearest, farthest and outermost bowls and fixed image positions, gets all four instructions of any state right. Most instructions use one of 12 relation and landmark pairs that are absent from the training data of the three-bowl pointer. The test set has 270 states, drawn from seeds disjoint from the pointer training scenes and from all earlier three-bowl sets. The states are balanced over the left-to-right order of the bowls in the image. A lookup from the relations, landmarks and polarity of an instruction to the left-to-right rank of its bowl, fitted on the other eight layouts, also guided which candidate states were kept and is right on 29.4\% of the instructions. The top-to-bottom order is not balanced, and the same lookup for it is right on 71.1\%. With restating, the three-bowl pointer is right on 54.0\% of the instructions that this second lookup gets right and on 72.4\% of the others.

\paragraph{Three-bowl pointer and restating step.}
The three-bowl pointer follows the recipe of the negation pointer, with 2,412 three-bowl training scenes added, each instruction with a single relation. A fixed rule reads only the instruction text and restates it in the words the pointer was trained on. A negated pair of relations becomes ``the black bowl that is not both R1 and R2'', a single negated relation ``the black bowl not R'', and an affirmative instruction stays as it is. Every restated test instruction is true of the instructed bowl and false of the other two. The restating step helps mostly on negated instructions, and with it the three-bowl pointer is ahead of the negation pointer in every column (Table~\ref{tab:h1}). The outermost-bowl rule takes the bowl farthest in the first named direction, or nearest to the landmarks for between and next to. It is right more often than the three-bowl pointer without restating, but it gets no pair right. Between and next to are almost always right, and the misses fall on instructions that join two relations, a form absent from the pointer's training data.

The restating rule was fixed on an earlier test set of 547 states, built the same way without the balancing, where the lookup above is right on 72.5\% of the instructions. On that set the three-bowl pointer reaches 49.0\% as written and 62.4\% with restating, and \method{} succeeds in 24.8\% of the episodes for X-VLA and 33.7\% for \pizf{}, against 0.6\% and 19.2\% for the baselines.

\begin{table}[t]
  \centering\footnotesize
  \setlength{\tabcolsep}{2.4pt}
  \begin{tabular}{l ccccc}
    \toprule
    \multicolumn{6}{l}{\textit{Pointer on the first frame of all 270 test states}} \\
    Pointer & All & Held & Neg. & Pair & Four \\
    \midrule
    Three-bowl + restate & \textbf{59.4} & \textbf{51.3} & \textbf{51.3} & \textbf{18.9} & \textbf{8.1} \\
    Three-bowl pointer & 50.2 & 40.2 & 32.6 & 12.2 & 3.0 \\
    Negation + restate & 53.8 & 43.0 & 41.7 & 10.1 & 4.4 \\
    Negation pointer & 48.1 & 36.5 & 30.2 & 8.8 & 3.0 \\
    Outermost-bowl rule & 53.5 & 45.2 & 50.0 & 0.0 & 0.0 \\
    \midrule
    \multicolumn{6}{l}{\textit{Closed loop, three-bowl pointer}} \\
    Policy & Succ. & Correct & Wrong & None & Excl. \\
    \midrule
    X-VLA, baseline & 0.3 & 23.1 & 0.9 & 98.8 & 50.0 \\
    X-VLA, no restating & \textbf{18.6} & \textbf{47.5} & 20.6 & 60.8 & 63.2 \\
    X-VLA, \method{} & \textbf{20.6} & \textbf{49.3} & 21.1 & 58.3 & 58.1 \\
    \midrule
    \pizf{}, baseline & 20.3 & 32.7 & 41.7 & 38.1 & 70.9 \\
    \pizf{}, no restating & 24.4 & \textbf{47.6} & 26.8 & 48.9 & 62.8 \\
    \pizf{}, \method{} & \textbf{25.4} & \textbf{52.1} & 23.3 & 51.3 & \textbf{54.0} \\
    \bottomrule
  \end{tabular}
  \caption{Three identical bowls (\%). Held: instructions with a held-out relation and landmark pair. Pair, Four: pairs joining two relations, and states, with all their instructions right. Negation pointer: retrained, like the three-bowl pointer, without the held-out pairs. Bottom: 1080 episodes per row; no restating: the instruction as written. Correct: the instructed bowl among episodes with a bowl on the plate. Wrong, None: another bowl or no bowl on the plate. Excl.: an excluded bowl among negated episodes with a bowl on the plate. Bold: the best pointer, and in Succ., Correct and Excl.\ as in Table~\ref{tab:main}.}
  \label{tab:h1}
\end{table}

\paragraph{Three bowls in the closed loop.}
Both policies run with their weights unchanged on the first ten test states of each layout, 360 episodes per seed with all four instructions, and three seeds. \method{} raises success by 20.3 points for X-VLA (95\% interval $[16.4, 24.3]$) and by 5.1 points for \pizf{} ($[0.4, 9.9]$). Without restating, the gains are 18.3 $[14.5, 22.2]$ and 4.1 $[-0.6, 9.0]$. The gain is largest on the 144 episodes whose instruction uses between or next to, 38.9 points $[26.4, 52.1]$ for X-VLA and 29.9 $[18.8, 41.0]$ for \pizf{}. On the 936 episodes whose instruction joins two relations it is 17.4 $[13.7, 21.3]$ for X-VLA and 1.3 $[-3.8, 6.5]$ for \pizf{}. When a bowl reaches the plate it is the instructed one in about half of the episodes.

\paragraph{Relation-swap pairs.}
A second set asks whether the pointer reads both relations of an instruction. Each of 412 new states carries four instructions that name a bowl by a left or right relation and a front or behind relation, and swapping one of the two words moves the target to another bowl, which gives 824 pairs. With or without the restating step, the three-bowl pointer picks the instructed bowl for 65.7\% of the instructions and for both instructions of 40.9\% of the pairs, against 33.3\% and 11.1\% by chance. Pairs that swap front and behind are harder than pairs that swap left and right. The negation pointer of Section~\ref{sec:method}, before the retraining for Table~\ref{tab:h1}, reaches 74.2\% and 56.3\%. On 27 of these states with all four instructions and three seeds, X-VLA succeeds in 33.0\% of the episodes and \pizf{} in 42.9\%.

\paragraph{Other languages.}
The multilingual pointer was retrained with every training instruction machine-translated into Chinese, Spanish and German, about a fifth of the training mixture. It trains for 3,659 steps, which gives it as many English samples as the negation pointer sees in 3,000. Both pointers then ran on the first frames of the CF-Spatial validation episodes and on the negation validation frames. The evaluation instructions come from a rule-based translator that applies a lexicon and grammar rules to the templates, with six distinct CF-Spatial instructions per language. Training used machine translation, whose artifacts are known to affect models \citep{park2024translation}, so the two wordings come from different sources. No Chinese evaluation instruction appears in training, though the closest pairs differ by a single character. With either training seed, retraining raises Chinese and German accuracy over all CF-Spatial tasks by at least 28 points and leaves English and Spanish unchanged there (Table~\ref{tab:lang}). On CF-Object validation frames, where the instruction names a grocery, English accuracy is 90.0\% before retraining, 89.3\% after it with seed 0 and 72.5\% with seed 1. Seed 1 never finds the ketchup or the tomato sauce and misses the barbecue sauce on 30 of 40 frames. Seed 0 misses the barbecue sauce on all of them. The same data with 3,000 training steps gives 98.3\% on Chinese frames, 80.8\% on German frames and 74.5\% on English CF-Object frames. We chose the longer schedule on these validation frames, and in the closed loop it adds about ten points in German and loses about five in Chinese for both policies. In the closed loop, with the seed-0 pointer, each policy runs the same 1,200 validation episodes with both pointers in each language, 600 for seed 0 and 300 for each of seeds 1 and 2 (Figure~\ref{fig:edits}c). In Chinese, the retrained pointer adds 24.6 points $[21.3, 28.1]$ for X-VLA and 17.3 $[13.4, 21.2]$ for \pizf{}, and in German 24.0 $[20.6, 27.4]$ and 15.4 $[11.8, 19.1]$. The two instructions that mention the ramekin carry nearly all of the German gain for both policies and most of the Chinese gain of X-VLA. Spanish success changes by $-0.4$ $[-1.9, 1.1]$ and $+1.9$ $[-1.2, 5.0]$. English success changes by $+0.1$ $[-1.4, 1.6]$ for X-VLA and $-3.2$ $[-6.4, 0.2]$ for \pizf{}. The seed-1 pointer ran on the same episodes in Chinese and German. It adds 20.1 points $[16.8, 23.4]$ for X-VLA and 11.0 $[7.7, 14.4]$ for \pizf{} in Chinese, and 25.7 $[22.3, 29.1]$ and 17.4 $[13.8, 21.0]$ in German. Brackets are 95\% state-bootstrap intervals.

\begin{table}[t]
  \centering\small
  \setlength{\tabcolsep}{3pt}
  \begin{tabular}{llccccc}
    \toprule
    Language & Pointer & All & Bowl & Other & Neg. & Aff. \\
    \midrule
    \multirow{3}{*}{English} & before & 100.0 & 100.0 & 100.0 & 99.4 & 99.4 \\
    & after & 100.0 & 100.0 & 100.0 & 99.3 & 98.3 \\
    & after, seed 1 & 100.0 & 100.0 & 100.0 & 99.5 & 99.4 \\
    \midrule
    \multirow{3}{*}{Spanish} & before & 100.0 & 100.0 & 100.0 & 98.3 & 97.3 \\
    & after & 100.0 & 100.0 & 100.0 & 99.1 & 98.1 \\
    & after, seed 1 & 100.0 & 100.0 & 100.0 & 99.4 & 99.8 \\
    \midrule
    \multirow{3}{*}{Chinese} & before & 58.7 & 76.0 & 50.0 & 82.9 & 51.0 \\
    & after & 93.3 & 98.0 & 91.0 & 95.0 & 96.0 \\
    & after, seed 1 & 86.7 & 74.5 & 92.8 & 97.4 & 97.1 \\
    \midrule
    \multirow{3}{*}{German} & before & 59.8 & 79.5 & 50.0 & 92.4 & 92.5 \\
    & after & 93.7 & 100.0 & 90.5 & 93.7 & 96.5 \\
    & after, seed 1 & 99.8 & 99.5 & 100.0 & 98.8 & 98.3 \\
    \bottomrule
  \end{tabular}
  \caption{The pointer before (the negation pointer) and after multilingual training (\%), first frames of the 600 CF-Spatial validation episodes and negation validation frames. Bowl, Other: the five relational bowl tasks and the cookie-box and ramekin tasks. Neg.: 815 negated pick queries on 300 generated scenes held out from pointer training. Aff.: their 480 affirmative counterparts on the same frames. A pick is correct inside the instructed object or within 2\,cm of it.}
  \label{tab:lang}
\end{table}

\paragraph{Relations on VLABench.}
The pointer before relational training marks the instructed object on 22.0\% of the first frames of relational validation episodes, and on 24.5\% where the relation asks for the instance that training demonstrations of the scene do not usually pick. Retrained on 994 further relational scenes, balanced between left and right, it is right on all 200 relational frames and loses 5 points on rarely requested objects. We measured its effect in the closed loop on an earlier X-VLA variant with other camera views (seed 0). With the same weights, its first grasp lands on the instructed object in 65.5\% of relational validation episodes, against 24.0\% with the earlier pointer and 63.5\% with ground-truth points. The X-VLA policy of Table~\ref{tab:vlb} reaches 35.5\% on the same validation states (seed 0), close to its test result.

\section{Prompts, Ablations and Failures}
\label{app:analysis}

This appendix gives the full results behind Section~\ref{sec:keep}, on when the policy should read the instruction, and Section~\ref{sec:analysis}, on what the gain depends on.

\paragraph{Training prompt.}
Table~\ref{tab:prompt} gives the success of each training prompt on the test sets. The half-fixed versions ran on CF-Object and negation only at test, so \method{} keeps the fixed prompt chosen on validation states. Against the fixed-prompt version, the CF-Object success of the half-fixed policies shown the instruction rises by 10.7 points for X-VLA ($[5.1, 16.2]$ over states, $[-1.1, 25.8]$ over tasks) and by 6.2 for \pizf{} ($[0.7, 12.0]$ and $[-5.8, 18.4]$). Table~\ref{tab:dropout} adds the wrong placements, the negation success of policies that were trained with the instruction and shown the fixed prompt at test, and the X-VLA episodes on CF-Object in which the first pick point of both the fixed-prompt and the instruction variant lies on the instructed item. These are 378 of the 450 paired episodes, and the gripper touches the instructed item in 300 of them with the fixed prompt and in 315 with the instruction. The \pizf{} runs did not log this point. The neutral prompt, ``pick up the black bowl and place it on the plate'', has the form of the training instructions and names no relation. With it, the policies trained with the instruction do no better on negation than with the fixed prompt. Both prompts are new to these policies and also lower their CF-Spatial success, for X-VLA from 54.7\% to 19.3\% (fixed) and 34.0\% (neutral) and for \pizf{} from 58.9\% to 34.9\% and 21.1\%. Section~\ref{sec:keep} therefore compares prompts on the half-fixed weights. Given the fixed prompt at test instead of the instruction, the half-fixed \pizf{} recovers most of its negation success (95\% state-bootstrap interval of the gain $[15.1, 30.9]$ points), mostly on ``not next to the plate'' and ``not between the plate and the ramekin'', and the CF-Object success of the half-fixed X-VLA falls by 4.7 points ($[-8.4, -0.9]$ over states, $[-13.1, 2.9]$ over tasks). On these weights the words raise X-VLA's success on four of the ten groceries, most on the tomato sauce, the chocolate pudding and the cream cheese, and lower it on four by smaller amounts. Of the 378 paired episodes with both first pick points on the instructed item, 157 succeed with the words and 134 without them.

The PEEK-style policies of Table~\ref{tab:prompt} train with the recipe, demonstrations and seeds of the fine-tuned baselines and keep the instruction and the wrist view. Only the front view changes, to the masked view that \pizf{} gets in \method{}, with the same three discs, rings and pointer. X-VLA then has no target-relative actions, re-centred view, extra tokens or warping, and \pizf{} has no close-up. PEEK itself also predicts a path for the gripper, which we leave out. Against the fine-tuned baselines, CF-Spatial success rises by 35.8 points for X-VLA (95\% state-bootstrap interval $[28.9, 42.7]$) and by 28.2 for \pizf{} ($[21.6, 34.9]$), and negation success by 9.9 ($[5.6, 14.5]$) and 12.3 ($[7.7, 17.3]$). Against \method{}, CF-Spatial success is lower by 10.0 ($[3.8, 16.7]$ over states, $[-3.1, 26.0]$ over tasks) and 16.2 points ($[9.6, 22.9]$ and $[1.6, 31.6]$). On the five bowl tasks X-VLA succeeds in 97.3\% of episodes against 91.3\% with \method{} and \pizf{} in 80.0\% against 88.0\%, and on the other ten tasks X-VLA in 15.7\% against 33.7\% and \pizf{} in 32.3\% against 52.7\%. On CF-Object \pizf{} is within 1.6 points of \method{} ($[-5.8, 8.9]$) and leaves a wrong item in the basket more often, 40.2\% against 25.6\%.

On VLABench we train X-VLA with \method{} once more, with the instruction of each episode in place of the fixed prompt of its task, and run it on the test states of Table~\ref{tab:vlb} with three seeds. Negation success falls from 14.0\% to 8.0\% (95\% state-bootstrap interval of the difference $[-11.0, -1.3]$ points). Success goes from 6.3\% to 9.0\% on rarely requested objects ($[-0.3, 6.0]$), from 14.0\% to 13.0\% on relational instructions ($[-5.7, 3.3]$) and from 39.3\% to 41.3\% on the original instructions ($[-3.0, 7.3]$). Over the three counterfactual kinds it changes by $-1.4$ points ($[-4.0, 1.0]$), after a gain of 4.0 on validation states with seed 0, and the policy ends more episodes without a stable grasp, 49.0\% against 40.1\%.

\begin{table}[t]
  \centering\small
  \setlength{\tabcolsep}{2.4pt}
  \begin{tabular}{ll ccc c}
    \toprule
    & & \multicolumn{2}{c}{Wrong} & Neg. & CF-Object \\
    \cmidrule(lr){3-4}\cmidrule(lr){5-5}\cmidrule(lr){6-6}
    Training & Test & CF-Sp. & CF-Obj. & Succ. & Succ., hit \\
    \midrule
    \multicolumn{6}{l}{\textit{X-VLA with \method{}}} \\
    fixed & fixed & 4.2 & 9.3 & 90.7 & 106 / 378 \\
    instruction & instruction & 3.8 & \textbf{6.2} & 52.8 & 210 / 378 \\
    instruction & fixed & \textbf{1.3} & -- & 29.9 & -- \\
    instruction & neutral & 6.4 & -- & 29.6 & -- \\
    half fixed & instruction & 4.7 & 9.8 & 89.8 & -- \\
    half fixed & fixed & 4.4 & 8.7 & 89.5 & -- \\
    \midrule
    \multicolumn{6}{l}{\textit{\pizf{} with \method{}}} \\
    fixed & fixed & 8.2 & 25.6 & 85.8 & -- \\
    instruction & instruction & 3.8 & 26.0 & 32.1 & -- \\
    instruction & fixed & 8.0 & -- & 43.8 & -- \\
    instruction & neutral & 16.4 & -- & 40.1 & -- \\
    half fixed & instruction & 6.2 & 20.2 & 59.0 & -- \\
    half fixed & fixed & 8.0 & 23.3 & 81.8 & -- \\
    \bottomrule
  \end{tabular}
  \caption{Prompt in training and at test (\%), test sets of Table~\ref{tab:main} with the second negation set$^\dagger$, three policy seeds pooled, first pointer seed. Half fixed: the fixed prompt in a random half of the training samples. Succ., hit: X-VLA CF-Object successes when the first pick point of both variants is on the instructed item. Bold: the best variant, whose 95\% state-bootstrap interval against each other one excludes zero.}
  \label{tab:dropout}
\end{table}

\begin{figure*}[t]
  \centering
  \includegraphics[width=\textwidth]{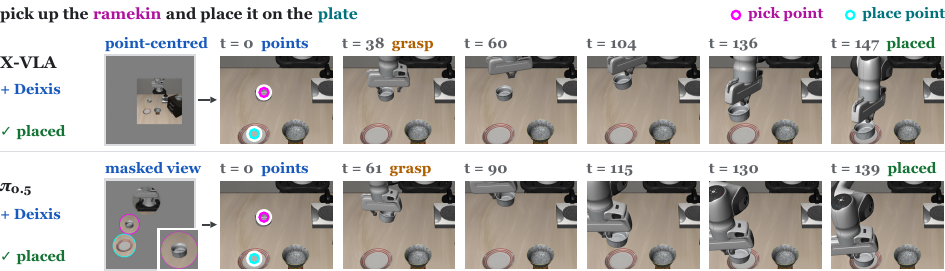}
  \caption{Example episode of both policies with \method{} on one CF-Spatial validation state of the ramekin task, given the same pick and place points. Left: the policy input at the first query. $t$: control step.}
  \label{fig:rollouts}
\end{figure*}

\paragraph{Ablations.}
In Table~\ref{tab:ablate}, robot-frame actions train X-VLA with actions in the usual absolute frame, where the approach is also bent along the line from the origin of that frame instead of the line from the target, no warping removes the approach warping and wrist greying from its training, no point tokens removes the two extra action-head tokens, and marker only draws the point on the full image with actions in the robot frame and gives the action head the image position of the point. Without close-up, \pizf{} gets no crop around the current point. Three X-VLA variants also ran on the test sets of Table~\ref{tab:main}. As on validation, removing the warping or the point tokens lowers CF-Spatial success, and marker only fails on CF-Object (Table~\ref{tab:ablate_test}).

\begin{table}[t]
  \centering\small
  \setlength{\tabcolsep}{3.5pt}
  \begin{tabular}{l cc cc c}
    \toprule
    & \multicolumn{2}{c}{CF-Spatial} & \multicolumn{2}{c}{CF-Object} & Neg. \\
    \cmidrule(lr){2-3}\cmidrule(lr){4-5}\cmidrule(lr){6-6}
    X-VLA variant & Succ. & Wrong & Succ. & Wrong & Succ. \\
    \midrule
    no warping & 41.8 & 4.2 & 23.1 & 8.7 & 86.4 \\
    no point tokens & 47.8 & 2.4 & 27.1 & 10.9 & 92.6 \\
    marker only & 23.8 & 48.4 & 0.0 & 96.7 & 54.0 \\
    \bottomrule
  \end{tabular}
  \caption{X-VLA ablations on the test sets (\%), three policy seeds pooled, first pointer seed, to be read against that seed of \method{} in Table~\ref{tab:seed}. Negation: second set$^\dagger$.}
  \label{tab:ablate_test}
\end{table}

\paragraph{Noisy points and paraphrases.}
Success falls gradually as Gaussian noise is added to the pointer's points (Table~\ref{tab:robust}). A shift of every point by 6 pixels leaves X-VLA unchanged and puts \pizf{} 2.5 points below the lower of two unperturbed runs, which themselves differ by 3.5 points. The second unperturbed run gives 53.2 for X-VLA and 63.2 for \pizf{}. We also rewrote the bowl instructions with three kinds of rule-based paraphrase. Lex.\ replaces content words, Syn.\ changes the syntactic frame, and Fronted moves the relational phrase to the front of the instruction. Both policies with \method{} stay within five points of their success with the original instructions under every kind, and both fine-tuned baselines place the wrong bowl in more than half of the paraphrased episodes.

\begin{table}[t]
  \centering\small
  \setlength{\tabcolsep}{3.2pt}
  \begin{tabular}{l cccccc}
    \toprule
    Points & None & $\sigma{=}4$ & $\sigma{=}8$ & Shift & Depth 2\% & Depth 5\% \\
    \midrule
    X-VLA & 53.8 & 47.8 & 35.3 & 54.0 & 52.0 & 41.3 \\
    \pizf{} & 66.7 & 57.8 & 46.7 & 60.7 & -- & -- \\
    \bottomrule
  \end{tabular}

  \vspace{4pt}
  \begin{tabular}{l cccc}
    \toprule
    Instruction & Orig. & Lex. & Syn. & Fronted \\
    \midrule
    X-VLA, fine-tuned & 18 / 42 & 1 / 75 & 8 / 75 & 17 / 58 \\
    X-VLA, \method{} & 95 / 1 & 95 / 1 & 94 / 0 & 94 / 1 \\
    \pizf{}, fine-tuned & 41 / 53 & 36 / 57 & 40 / 57 & 39 / 56 \\
    \pizf{}, \method{} & 91 / 1 & 89 / 2 & 92 / 1 & 86 / 2 \\
    \bottomrule
  \end{tabular}
  \caption{Robustness of \method{}, CF-Spatial validation, seed 0. Top: success (\%) under perturbed points, 600 episodes per cell. $\sigma$: Gaussian pixel noise on every point of the 256-pixel front image. Shift: 6 pixels to the right. Depth: X-VLA's depth scaled by $1+\epsilon$, $\epsilon$ of the given standard deviation. Bottom: success / wrong placements (\%) under paraphrases, 100 episodes per cell.}
  \label{tab:robust}
\end{table}

\paragraph{The wrist image of \pizf{}.}
\label{app:wrist}
With the full wrist image, \pizf{} with \method{} places a wrong object in a third of the CF-Spatial validation episodes. Re-rendering the wrist image without the bowl of the training instruction, with the simulation untouched, turns 51 of 93 such episodes on states 0--19 (seed 0) into successes, against 10 when another object is removed, so the close view of the trained object pulls the policy back to it. Showing the wrist image only once the gripper is near its current target cuts wrong placements from 33.2\% to 10.5\% (seed 0), and the close-up raises success further. Taking the wrist image away from the baseline does not help it, since it then loses nearly half of its counterfactual successes.

\paragraph{CF-Object.}
\label{app:cfobject}
On CF-Object validation states, the gripper of X-VLA with \method{} touches the instructed object in 68.3\% of episodes, but more than half of these touches end with the object outside the basket. Success there varies widely across the ten tasks, from 80\% for the alphabet soup to under 10\% for the butter, the orange juice and the salad dressing. On the test states of Table~\ref{tab:main} with the first pointer seed, the first pick point lay off the instructed object in 38 of the 42 wrong placements of X-VLA. On another 150 new CF-Object states drawn the same way, X-VLA with ground-truth points succeeds in 38.4\% of episodes and places the wrong object in 2 of 450.

\begin{table}[t]
  \centering\small
  \setlength{\tabcolsep}{2.8pt}
  \begin{tabular}{r l cc cc}
    \toprule
    & & \multicolumn{2}{c}{X-VLA} & \multicolumn{2}{c}{\pizf{}} \\
    \cmidrule(lr){3-4}\cmidrule(lr){5-6}
    & Instructed object & Base & \method{} & Base & \method{} \\
    \midrule
    1 & cookie box & 0.0 & 0.0 & 6.7 & 71.1 \\
    2 & ramekin & 0.0 & 65.6 & 0.0 & 8.9 \\
    3 & cookie box & 0.0 & 3.3 & 10.0 & 60.0 \\
    4 & cookie box & 0.0 & 0.0 & 20.0 & 65.6 \\
    5 & ramekin & 0.0 & 46.7 & 0.0 & 34.4 \\
    6 & ramekin & 0.0 & 71.1 & 0.0 & 30.0 \\
    7 & bowl on the cookie box & 33.3 & 100.0 & 96.7 & 98.9 \\
    8 & cookie box & 0.0 & 3.3 & 30.0 & 61.1 \\
    9 & cookie box & 0.0 & 11.1 & 20.0 & 71.1 \\
    10 & bowl next to the ramekin & 0.0 & 71.1 & 16.7 & 90.0 \\
    11 & ramekin & 0.0 & 62.2 & 0.0 & 42.2 \\
    12 & bowl next to the plate & 0.0 & 95.6 & 0.0 & 96.7 \\
    13 & bowl on the cabinet & 53.3 & 92.2 & 96.7 & 88.9 \\
    14 & bowl on the cabinet & 20.0 & 98.9 & 3.3 & 68.9 \\
    15 & ramekin & 0.0 & 73.3 & 0.0 & 33.3 \\
    \bottomrule
  \end{tabular}
  \caption{CF-Spatial test success per task (\%), ten states and three policy seeds per cell, \method{} averaged over three pointer seeds (Figure~\ref{fig:outcomes}a). Base: the fine-tuned baseline.}
  \label{tab:cf_tasks}
\end{table}

\paragraph{Unfamiliar objects.}
The cookie box and the ramekin are never goal objects in LIBERO and are excluded from the scripted demonstrations. On the CF-Spatial test states the X-VLA gripper touches the instructed object in 97\% of these episodes, yet most end with no object on the plate. X-VLA with \method{} completes most ramekin tasks and almost no cookie-box task. The scripted controller of Table~\ref{tab:ablate} completes nearly every ramekin task and no cookie-box task, because it takes the box for a round object and grasps it by the rim.

\paragraph{Example episode.}
Figure~\ref{fig:rollouts} shows a qualitative example, both policies with \method{} on one validation state of the ramekin task, where the pointer gives both the same pick and place points.

\end{document}